\pdfoutput=1
\documentclass[lettersize, journal]{IEEEtran}

\usepackage{cite}
\usepackage{hyperref}
\usepackage{url}
\usepackage{float}
\usepackage{amsmath}
\usepackage{graphicx}
\usepackage[table]{xcolor}

\usepackage{multirow}
\usepackage{makecell}
\usepackage{threeparttable}
\usepackage{algorithm}
\usepackage{algorithmic}
\usepackage{bm}
\usepackage{mathtools, nccmath}
\usepackage{booktabs}
\usepackage{adjustbox}
\makeatletter
\def\fnum@table{\tablename~\thetable}
\makeatother

\usepackage{caption}
\usepackage{amsmath,amsfonts}
\usepackage{algorithmic}
\usepackage{algorithm}
\usepackage{array}
\usepackage[caption=false,font=scriptsize,labelfont=sf,textfont=sf]{subfig}
\usepackage{textcomp}
\usepackage{stfloats}
\usepackage{url}
\usepackage{verbatim}
\usepackage{graphicx}
\makeatletter
\renewcommand{\@biblabel}[1]{[#1]\hfill}
\makeatother

\usepackage{tikz}
\newcommand{\emptyimgbox}[1][0.20\linewidth]{%
  \begin{tikzpicture}
    \path[use as bounding box] (0,0) rectangle (#1,#1);
    \fill[white] (0,0) rectangle (#1,#1);
    \draw[dashed, line width=0.3pt, color=black!60] (0,0) rectangle (#1,#1);
  \end{tikzpicture}%
}

\usepackage{enumitem}

\begin{document}

\title{\fontsize{23pt}{26pt} \selectfont
Spectral-Palm: A Fourier-based Framework for Contactless Palmprint Identification on Edge Devices}

\author{{Kwun Wai Chan, Ajay Kumar}

\thanks{Authors are with the Department of Data Science and Artificial Intelligence, The Hong Kong Polytechnic University, Hung Hom, Kowloon, Hong Kong.}}

\maketitle

\begin{abstract}
This paper introduces a lightweight, spectral-domain framework for accurate contactless palmprint identification. Existing CNN-based methods demonstrate great performance, but they face limitations due to their restricted receptive field, which can hinder the acquisition of global palmprint features. To address this challenge, we employ Fourier convolutions within a compact CNN, enabling simultaneous extraction of local textures and global structures to uncover rich and discriminative embeddings. We rigorously evaluate the proposed approach across multiple contactless palmprint datasets, using cross-dataset and challenging match protocols, and benchmark it against recently published methods. Our results indicate significant improvements in both match accuracy and efficiency, highlighting the method's superior balance of performance and computational cost. Specifically, the proposed model achieves 27\% fewer parameters compared to MobileNetV3 and only 0.07 GFLOPs, which is 77\% smaller compared to the recent method. These improvements make the approach particularly well-suited for deployment on resource-constrained mobile and edge devices, where low latency and minimal memory footprint are critical.  
\end{abstract}

\begin{IEEEkeywords}
  hand biometrics, contactless palmprint identification, lightweight models, mobile biometrics 
\end{IEEEkeywords}

\section{Introduction\label{introduction}}

\IEEEPARstart{A}{CCURATE} contactless palmprint identification has emerged as a highly promising biometric. valued for its non-intrusiveness, and improved hygiene with a high level of resistance to impersonation. Its strong security makes it ideal for critical uses in fintech, access control, and healthcare. The technology has moved beyond prototypes, with current applications in e-payments, smart turnstiles, and mobile platforms. Support from industry leaders like Tencent \cite{tencentcloudlaunchespalmveinbiometrics2024} or Visa \cite{pressherevisabeginspilotsnew, tencentpartnersvisabringpalmpayment} indicates growing confidence in its widespread adoption. This momentum is consistent with broader market projections: the global contactless biometrics market is forecast \cite{contactlessbiometricsmarketworth398billion} to grow from USD 19.7 billion in 2022 to USD 39.8 billion by 2027. 

Despite the rapid progress, the full practical potential of contactless palmprint technology will depend on addressing several persistent technical and deployment challenges on edge devices, including cross-device and cross-domain performance degradation, scarcity of large, diverse, operationally realistic datasets for benchmarking and generalization. Several recent studies have shown \cite{videobasedmobilepalmprintdatasetilluminationrobustdeep2025} that the uncontrolled lighting, free hand movements, and differences between smartphones can all significantly affect recognition performance, thus requiring a illumination-invariant and generalizable palmprint feature  representation learning method. 

Another research challenge is deploying palmprint identification on edge devices, requiring low latency and high privacy, which constrains model size, computation (FLOPs), memory footprint, and power. The recent mobile palmprint system in \cite{mobilecontactlesspalmprintrecognitionusemultiscale2024} reports a template extraction time of 18 ms in a Samsung Galaxy S22, and this device, which integrates a powerful system-on-chip (SoC), offers low-latency on-device computation. Therefore, low-latency performance reported on such powerful hardware may not reflect the practical deployment constraints on lower-end edge devices so the research on palmprint systems under low-end, resource-constrained devices remains insufficient.

\subsection{Our Work and Key Contributions}
Standard Convolutional Neural Networks (CNNs) struggle to capture global dependencies, while Vision Transformers address this but are too computationally intensive, especially on edge devices like common smartphones. This paper proposes to bridge this gap and introduces an approach for completely contactless palmprint identification by integrating a Fourier Convolution Block (FCB) into a lightweight CNN. Our architecture enhances the receptive field of the CNN while remaining lightweight, providing a practical trade-off between the high performance of ViTs and the efficiency required for edge computing. We validate our method through extensive experimentation across a wide array of public datasets that represent real-world variability/challenges. We also incorporate synthesized palmprint images during training to enhance the model's resilience to domain shifts and boost performance for complex cross-database scenarios. The comprehensive evaluation presented in this paper indicates superior performance across challenging testing protocols, including rigorous cross-database and cross-session benchmarks, along with a significant reduction in computational complexity.

\begin{figure*}[ht]
    \centering
    \includegraphics[width=\textwidth]{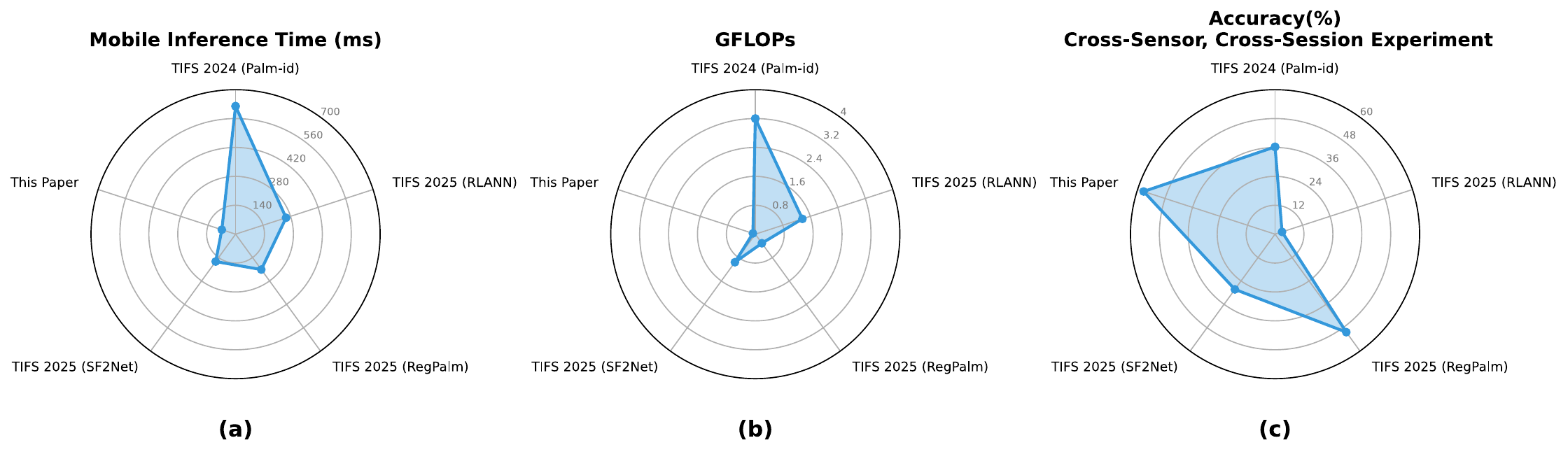}
    \caption{Comparative performance evaluation demonstrating the suitability of our method for edge devices: (a) Mobile inference time measured on a general-purpose smartphone \cite{pococ65specs}; (b) Computational complexity evaluated in GFLOPs; and (c) Match accuracy on a highly challenging public dataset \cite{palmprintverificationsmartphonesdatabase}, assessed under a rigorous \textit{cross-database}, \textit{cross-device}, and \textit{two-session} protocols.}
    \label{radar_chart}
\end{figure*}

\begin{figure*}[ht]
    \centering
    \includegraphics[width=\textwidth]{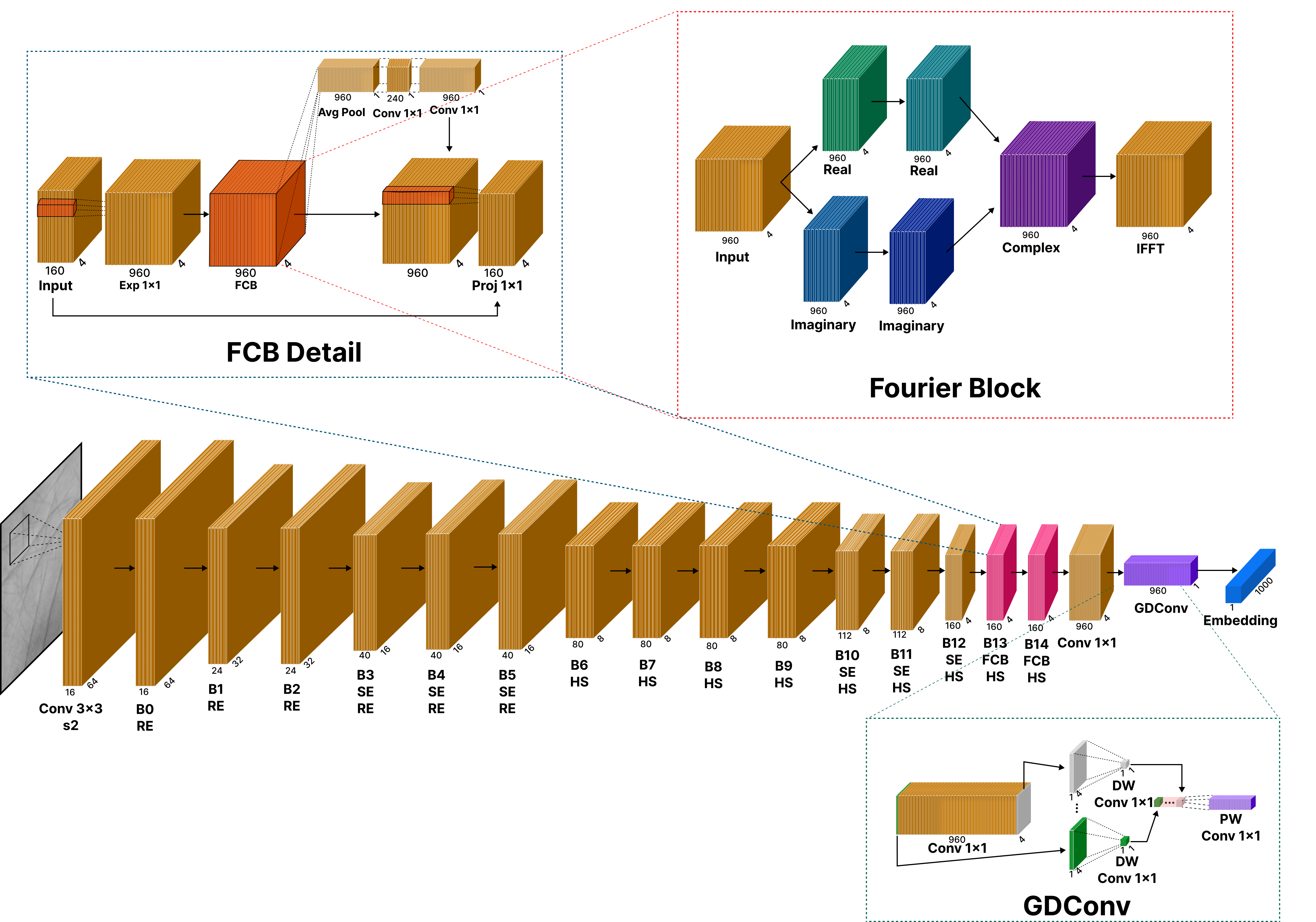}
    \vspace{-13pt}
    \caption{Our framework for contactless palmprint identification on edge devices.}
    \label{Overview_Model_Structure}
\end{figure*}

The key contributions from this paper can be summarized as follows:
\begin{enumerate}[itemsep=10pt] 
    \item This paper proposes a spectral-domain framework that optimizes contactless palmprint identification for edge devices and addresses computational bottlenecks of deep network-based biometric models. By shifting processing to the frequency domain, our method can bypass the depth requirements of traditional CNNs and capture complex global palm features in a single operation. This approach significantly reduces computational overhead, delivering high-accuracy identification robust to real-world contactless palmprint variations within the limited computational and memory budgets of IoT and mobile platforms.
    \item We provide a thorough performance analysis using Receiver Operating Characteristic (ROC) curves and Cumulative Match Characteristic (CMC) evaluations. In addition, we assess Open Set performance using False Negative Identification Rate (FNIR) and False Positive Identification Rate (FPIR) plots. We also benchmark our method against more recent contactless palmprint identification methods, e.g., RLANN \cite{jointfingervalleypointsfreeroidetection2025}  or RegPalm \cite{regpalmlargescaleopensetpalmprintrecognitionreducing2025}, validating the effectiveness of the proposed approach. 
    \item To complement our quantitative results, we perform an ablation study to validate the impact of key modules and utilize saliency maps to interpret the model's focus. This paper also presents an analysis of failure cases across challenging datasets \cite{polyuiitdcontactlesspalmprintimagesdatabaseversion, palmprintverificationsmartphonesdatabase, 11khandsdataset} to identify key degradation factors such as extreme illumination and motion blur. These findings are crucial for establishing reliable benchmarks and advancing subsequent work.
    \item We provide a comparative analysis of the time complexity to evaluate the suitability of our approach for real-time applications and deployment on edge devices (Fig. \ref{radar_chart}), validated through on-device inference benchmarking on a resource-constrained mobile platform.
\end{enumerate}
\vspace{1em}
The rest of this paper is organized as follows: Sec. II presents a summary on related and recent work. Sec. III presents motivation behind the design of our framework and also details our framework for completely contactless palmprint identification on edge devices. Sec. IV presents comprehensive experimental evaluation, including database configurations, evaluation protocols (all-to-all and two-session), cross-database performance analysis, and time complexity assessment. Sec. V discusses the results through visualization, ablation studies and failure case analysis. Finally, Sec. VI summarizes the conclusions of this paper.
\section{RELATED WORK\label{related_work}}

\subsection{Palmprint Recognition Methods}
Early research on palmprint recognition relied on hand-crafted unique features such as a group of principal lines, which are believed to be unique and stable for personal identification. These traditional methods developed coding-based or statistical approaches that utilize patterns from the palmprint images. While these methods are computationally efficient, their representation capability is limited by the fixed filter designs, which require these algorithms to select specific parameters for various scenarios, such as in \cite{3dfeaturedescriptorrecoveredsingle2d2016}. To address these limitations, some research has introduced feature learning and dictionary learning-based algorithms to accurately match palmprint images, such as \cite{phasebasedpalmprintidentificationconvolutionalsparsecoding2022} use a Convolutional Sparse Coding (CSC) method to optimize phase templates in the frequency domain, balancing matching accuracy with computational cost. Reference \cite{discriminativemultiviewlearningrobustpalmprintfeature2024} introduced a discriminative multiview learning framework, learning projection matrices from hand-crafted features (e.g., LBP and Gabor) to generate robust binary codes. However, these methods still rely on shallow architectures or specific signal processing priors.

Recently, research has increasingly focused on the deep learning-based methods, with Convolutional Neural Networks (CNNs) emerging as the dominant approach. CNNs have achieved remarkable accuracy by learning features from palmprint datasets. However, CNNs primarily focus on local features due to the limited effective receptive fields. To capture global information, deeper networks or larger kernels are required, which inevitably leads to high computational costs. To address the limitation of the receptive fields of CNNs and emphasize the joint modeling of local textures and global structures. Reference \cite{contactlesspalmprintrecognitionchildren2023, mobilecontactlesspalmprintrecognitionusemultiscale2024, sf2netsequencefeaturefusionnetworkpalmprint2025} explored mechanisms for combining CNNs and Vision Transformers (ViTs)\cite{imageworth16x16wordstransformersimage2021} to capture long-range dependencies and local textures, utilizing self-attention mechanisms in images to better handle global receptive fields and achieve state-of-the-art performance in various vision tasks. However, the time complexity of the ViTs attention mechanisms is a significant challenge for real-time inference on edge hardware. Some references continue to utilize CNNs to enhance performance. Reference \cite{jointfingervalleypointsfreeroidetection2025}  proposed finger-valley-points-free ROI detection with recurrent layer aggregation, providing an end-to-end framework that is particularly suitable for unconstrained and open-environment palmprint recognition. Reference \cite{regpalmlargescaleopensetpalmprintrecognitionreducing2025}  presents another promising effort to address large-scale open-set recognition by reducing pattern variance through unified palm orientations and pairwise palmprint registration.

As an efficient alternative, spectral methods based on the Fourier transform have gained attention, which can allow capture global information. Reference \cite{fourierconvolutionblockglobalreceptivefield2025} has demonstrated that Fourier-based layers can effectively expand the receptive field of neural networks in medical images for MRI applications. In this paper, we adopt this method for palmprint recognition to enhance a lightweight CNN backbone, bridging the gap between the efficiency of CNNs and the global modeling capability of ViTs. On the other side, \cite{learningfrequencyawarecommonfeaturevisnirheterogeneous2024} details a Fourier-based feature learning network that selects common features in the frequency domain to reduce the gap between visible (VIS) and near-infrared (NIR) palmprints for heterogeneous palmprint recognition.

In this work, we select \cite{mobilecontactlesspalmprintrecognitionusemultiscale2024, jointfingervalleypointsfreeroidetection2025, sf2netsequencefeaturefusionnetworkpalmprint2025, regpalmlargescaleopensetpalmprintrecognitionreducing2025} as baselines for comparison because they represent recent state-of-the-art (SOTA) contactless palmprint recognition systems. The method proposed in \cite{contactlesspalmprintrecognitionchildren2023} is excluded from the current comparison, as it has been comparatively evaluated in \cite{mobilecontactlesspalmprintrecognitionusemultiscale2024}. Therefore, we exclude it from our comparative analysis to avoid redundancy. Reference \cite{mobilecontactlesspalmprintrecognitionusemultiscale2024}  were designed for mobile with a CNNs and ViTs hybrid structure, which can explore the trade-off between the lightweight model and compression. A limitation with reference \cite{sf2netsequencefeaturefusionnetworkpalmprint2025} is its use of a less challenging dataset. It fails to incorporate challenging databases such as MPD, which involve cross-sensor variations. Moreover, the cross-database evaluation is incomplete as it lacks ROC curves, reporting only the EER. Reference \cite{jointfingervalleypointsfreeroidetection2025}  only conducted closed-set and open-set evaluation, which misses the cross-database evaluation as well as model pre-training details.  Reference \cite{regpalmlargescaleopensetpalmprintrecognitionreducing2025}  only presented the open-set evaluation and missed the cross-database testing. Besides, both \cite{jointfingervalleypointsfreeroidetection2025} and \cite{regpalmlargescaleopensetpalmprintrecognitionreducing2025} open-set evaluations do not report the FNIR and FPIR plots. Finally, all the comparison in those references do not provide exact number of genuine and impostor match scores in their test protocols, which makes it very difficult for the reproducibility.

\subsection{Synthetic Data Augmentation in Biometrics}
Deep learning-based models are known to require large dataset  for training. Large-scale, high-quality biometric databases is challenging due to privacy concerns. Many public databases for palmprint is small-scale. This data scarcity often leads to overfitting, especially when training on small-scale public databases. To address the problem, some research has investigated the create synthetic data. Generative Adversarial Networks (GANs) and diffusion models have been employed to generate realistic biometric samples \cite{genpalmcontactlesspalmprintgenerationdiffusionmodels2024, bezierpalmfreelunchpalmprintrecognition2022, rpgpalmrealisticpseudodatagenerationpalmprintrecognition2023, pfigpalmcontrollablepalmprintgenerationpixelfeature2025, diffpalmrealisticpalmprintgenerationpolynomialcreases2025}. Following this trend, our work leverages these synthetic samples as a data augmentation strategy to enhance the generalization capability of our model, specifically for cross-database evaluation where domain shift is a critical issue.

\section{Motivation and Our Framework\label{motivation}}
This section details our framework for contactless palmprint identification. The motivation for the significance of expanding the effective receptive field of such a network is threefold: 1) Challenges with standard CNNs: Widely popular CNNs like ResNet \cite{deepresiduallearningimagerecognition2016} or MobileNet \cite{mobilenetsefficientconvolutionalneuralnetworksmobile2017} have a small and slowly growing receptive field. In order to understand the global palmprint features, e.g., the relationship between the life line (radial longitudinal crease), the heart line (distal transverse crease), and the head line (proximal transverse crease), a standard CNN must be very deep, which can significantly increase computational complexity. 2) Challenges with contactless palmprint acquisition: Completely contactless imaging (generally with six degrees of freedom) introduces significant scale variations and elastic deformations (e.g., involuntary hand stretching/closing). A network with a small receptive field struggles with such local distortions because it can't perceive the palm's stable global structure. 3) Limitations with global features: Traditional CNNs largely focus on global palmprint appearance, extracting only the most discriminative cues. This is problematic when local regions are affected by deformations. Global-only models cannot provide accurate contactless palmprint identification, largely because they are sensitive to inherent spatial variability.

We adopt a Fourier convolutional block (FCB) to enhance the CNN's receptive fields, generating rich feature embeddings while maintaining low inference time. The primary advantage of this spectral-domain approach is its ability to capture global palmprint patterns, such as textures, effectively bridging the gap between local details and global context. This offers a distinct advantage over recent methods that rely on Vision Transformers (ViTs), which incur significantly higher computational costs.

\subsection{Convolutional Network for Palmprint Embedding}
The block diagram of the proposed framework for generating robust, high-fidelity feature embeddings is shown in Fig. \ref{Overview_Model_Structure}. Designed for efficient operation on edge devices, this architecture is built on a MobileNetV3 \cite{searchingmobilenetv32019} backbone and trained with a large-margin cosine loss \cite{cosfacelargemargincosinelossdeep2018}. The model processes 128$\times$128 normalized grayscale ROI palmprint images to generate a 1000-dimensional embedding. We introduce the Frequency-domain Convolution Block (FCB) as a key component, replacing the terminal inverted residual blocks to endow the model with a global frequency-domain perspective. Our structural refinements also include replacing the Global Average Pooling (GAP) layer with a Global Depthwise Convolution (GDConv) and an optimized pointwise output layer. The empirical justifications and reasons for these architectural enhancements are provided in Sec. \ref{Ablation Analysis}.

\subsection{Fourier Convolution Block}
To capture long-range dependencies while preserving a lightweight architectural footprint, we incorporate the Fourier Convolution Block (FCB) into our backbone network. Conventional small-kernel CNNs are constrained by limited receptive fields, while ViTs \cite{contactlesspalmprintrecognitionchildren2023,mobilecontactlesspalmprintrecognitionusemultiscale2024,sf2netsequencefeaturefusionnetworkpalmprint2025} and large-kernel CNNs can offer global perception, but they incur prohibitive computational costs. To address this trade-off, the depth-separable FCB translates spatial convolutions into frequency-domain multiplications, providing a global receptive field with minimal time complexity.

Firstly, the spatial feature map f(x,y)  transformed into the corresponding frequency-domain representation F(u,v)\ using the Discrete Fourier Transform (DFT) as follows:
\begin{equation}
    F\left(u,v\right)=\sum_{x=0}^{M-1}\sum_{y=0}^{N-1}\frac{f\left(x,y\right)}{MN}e^{-2\pi j\left(\frac{xu}{M}+\frac{yv}{N}\right)}
\end{equation}
Where M and N represents the size of the feature map while (u,v ) are the respective indices for frequency domain representation. Next, a Fourier Convolution is performed by element-wise multiplication of the frequency features with a learnable weight matrix. This learnable weight matrix W in the frequency domain acts as a soft filter, dynamically emphasizing or suppressing specific frequency components, such as low- or high-frequency components. The size of W is the same as the input feature map. The multiplication in the frequency domain is equivalent to convolution in the spatial domain with the same large CNN kernel \cite{fourierconvolutionblockglobalreceptivefield2025}. 
\begin{equation}
    Y\left(u,v\right)=F\left(u,v\right)\odot W\left(u,v\right)             
\end{equation}
where the $\odot$ represents element-wise multiplication to generate convoluted output$\ Y\left(u,v\right)$. Finally, an Inverse Discrete Fourier Transform (IDFT) projects the features back into the spatial domain as follows:
\begin{equation}
    f\left(x,y\right)=\sum_{u=0}^{M-1}\sum_{v=0}^{N-1}Y\left(u,v\right)e^{2\pi j\left(\frac{xu}{M}+\frac{yv}{N}\right)}
\end{equation}

In practice, because the input feature maps are real-valued, we can optimize this process by using the Real Fast Fourier Transform (rFFT) and its inverse (irFFT). To optimize for edge deployment, we utilize the rFFT, leveraging the conjugate symmetry of real-valued feature maps to reduce memory usage and computational overhead by half as compared to standard FFT implementations.

\subsection{Global Depthwise Convolutions}
We also replace the final Global Average Pooling (GAP) layer with a Global Depthwise Convolution (GDConv). Unlike GAP, which assigns equal weight to all spatial positions and thereby discards valuable spatial information, GDConv uses a learnable weight matrix with the same dimensions as the input feature map. This enables the model to learn the relative importance of different spatial regions, such as the center versus the corners, independently for each channel. It's implemented as a dot product between the feature map $f_c(x,y)$ and the learned weight matrix W for each channel. This approach captures unique spatial features effectively, but without the massive parameter count required by a fully connected layer. The scalar output  $y_c$  from the c-th channel is generated as follows:
\begin{equation}
    y_c=\sum_{x=0}^{M-1}\sum_{y=0}^{N-1}{f_c(x,y)}W_c\left(x,y\right)
\end{equation}
where $W_c\left(x,y\right)$ represents the respective c-th channel kernel weights.

To compare palmprint images, we compute the cosine similarity between their embeddings. The model outputs L2-normalized embeddings ($\hat{e}=e/\parallel e\parallel_2$), and the final match score (s) is obtained using the dot product of the normalized gallery and probe embeddings (${\hat{e}}_g$ and ${\hat{e}}_p$, respectively): $s={\hat{e}}_g\cdot{\hat{e}}_p$.
\section{EXPERIMENTS AND RESULTS\label{experiment_result}}
In this section, we present cross-database experimental results to ascertain the effectiveness of the proposed model. We acquired 10 publicly available databases for the performance evaluation. The GenPalmDB \cite{genpalmcontactlesspalmprintgenerationdiffusionmodels2024} is the synthesized dataset that uses diffusion probabilistic model to synthesize palm images. This dataset is only used in the pre-training and serves as an augmentation method. The Tongji contactless palmprint database \cite{tongjicontactlesspalmprintdataset} has shown to achieve very high accuracy, e.g. 100\% \cite{moreaccuratematchingcontactlesspalmprintimages2019}, and therefore it was not considered in our evaluations. All models are evaluated under standardized all-to-all and two-session protocols across multiple public benchmarks.

\subsection{Databases and Experimental Method}
\begin{figure}[!t]
    \centering
    \subfloat{\includegraphics[width=0.7in]{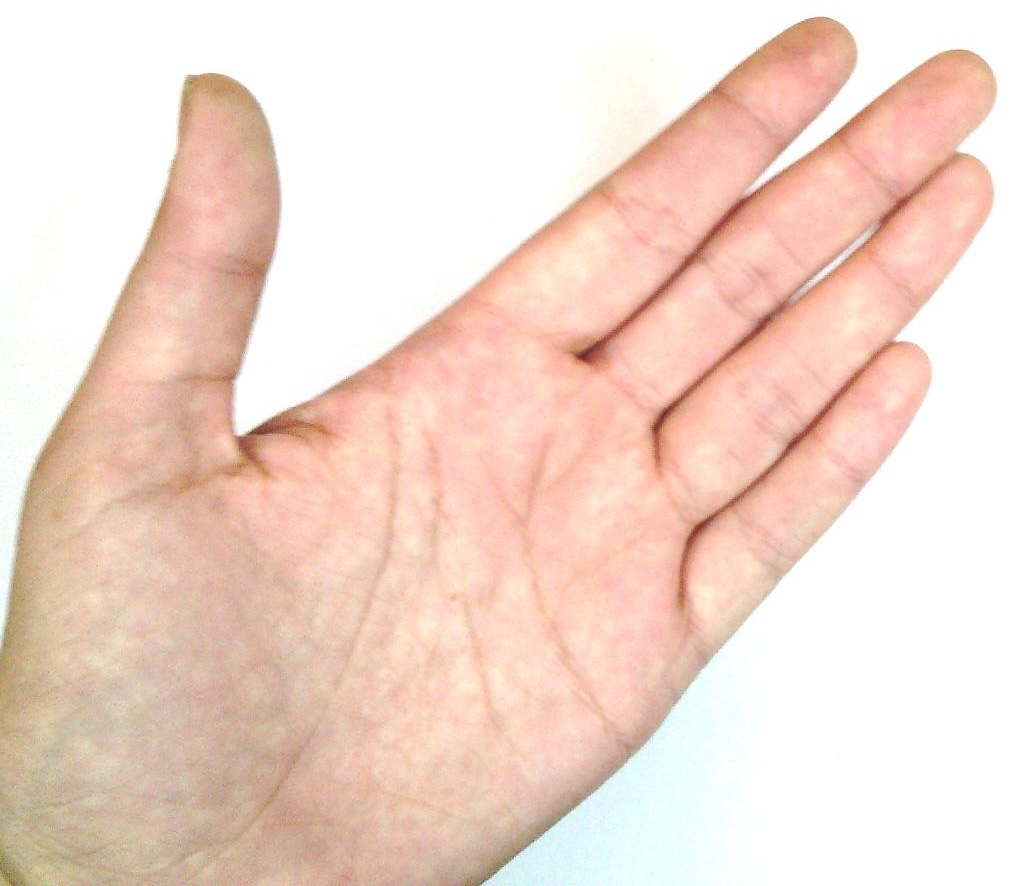}%
    \label{}}
    \hfill %
    \subfloat{\includegraphics[width=0.7in]{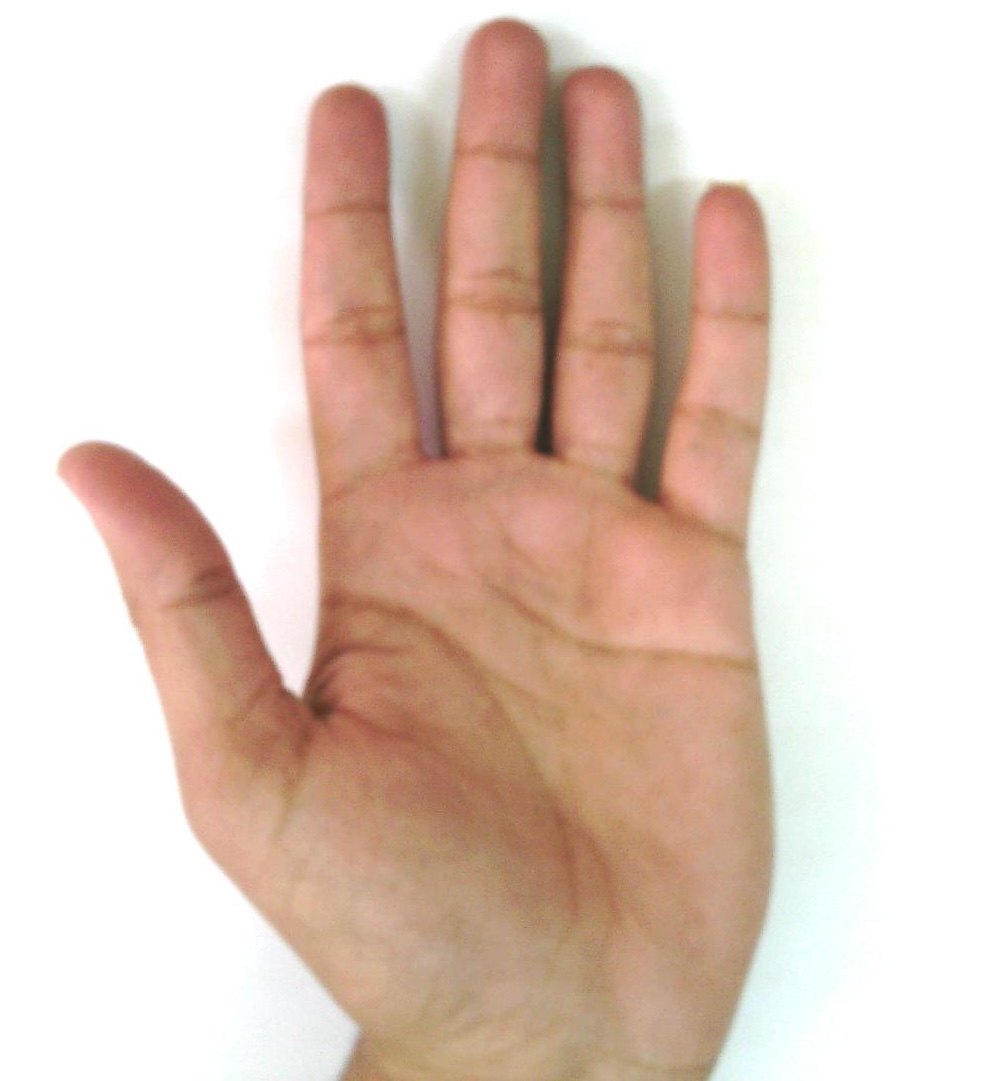}%
    \label{}}
    \hfill %
    \subfloat{\includegraphics[width=0.7in]{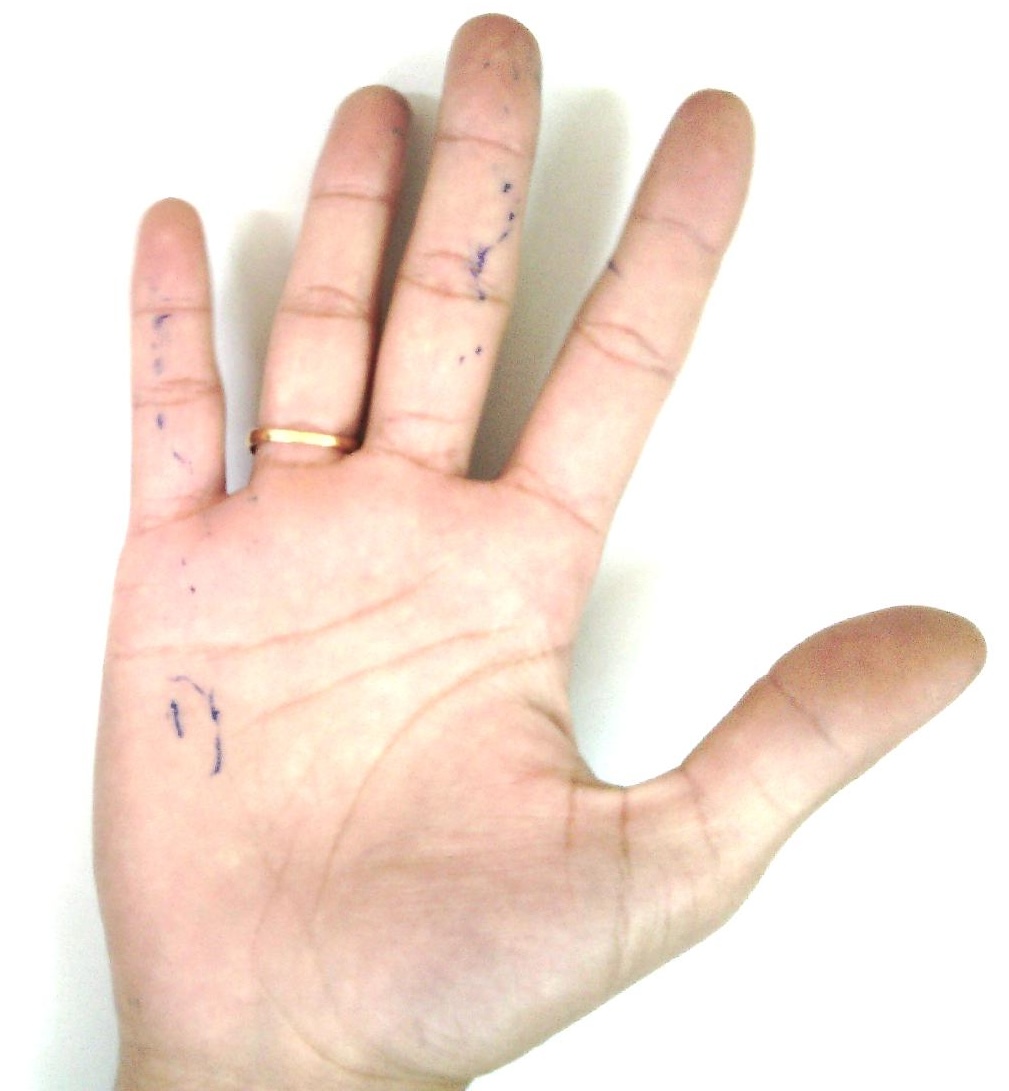}%
    \label{}}
    \hfill %
    \subfloat{\includegraphics[width=0.7in]{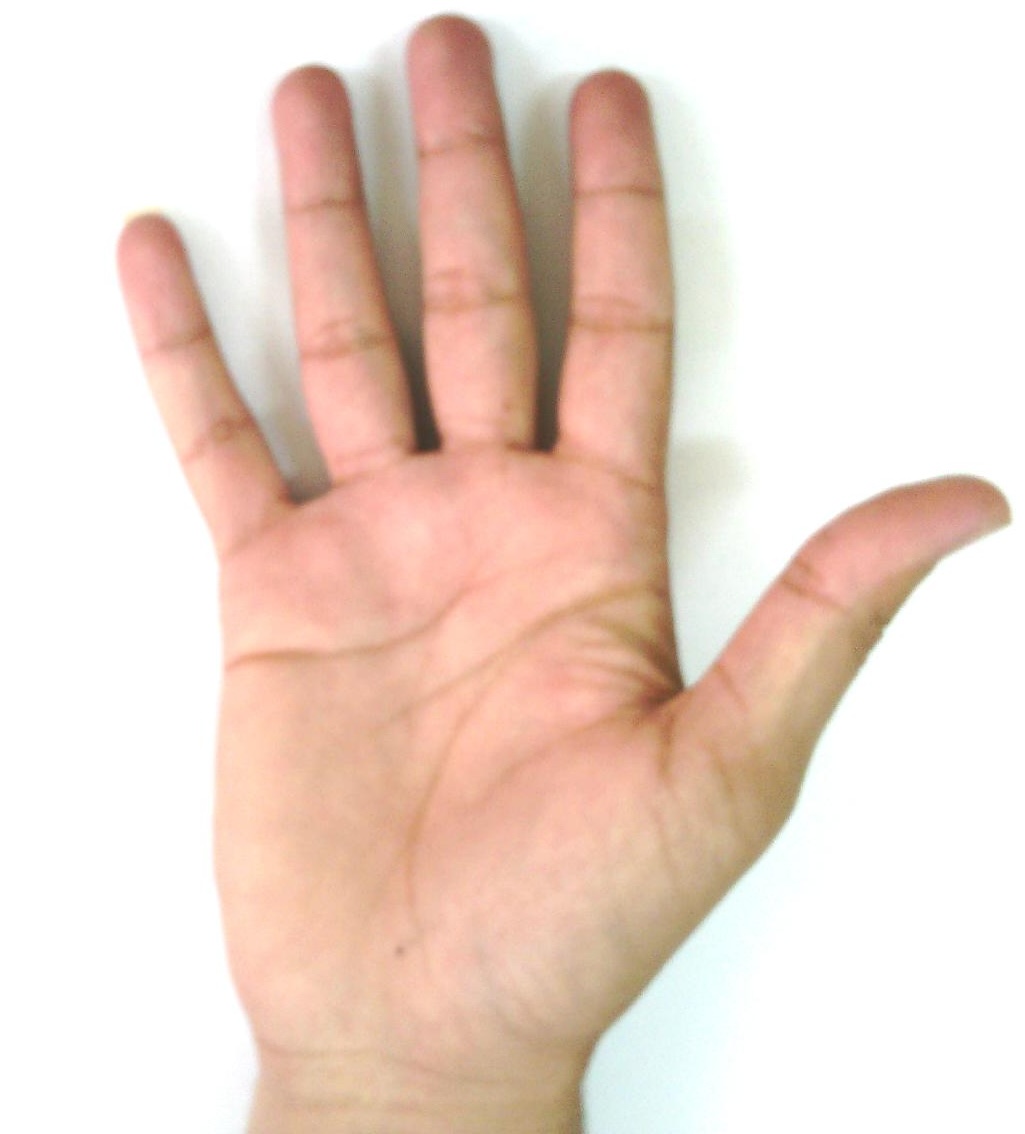}%
    \label{}}
    
    \caption{Sample images from the K11-Hand database \cite{11khandsdataset}}
    \label{fig:Sample of K11-Hand database}
\end{figure}

\begin{table*}[t]
\centering
\scriptsize
\caption{Summary on public datasets used for training and performance evaluation (left hand/ right hand)}
\label{Database Used in Training and Testing Experiments}
\resizebox{\textwidth}{!}{%

\begin{tabular}{p{2.5cm}c c c c c c c c c}

\toprule
Database 
& \makecell{Within-Database\\(Train)} 
& \makecell{Within-Database\\(Test)} 
& \makecell{Two-Session\\Within-Database\\(Train)} 
& \makecell{Two-Session\\Within-Database\\(Test)} 
& \makecell{Cross-Database\\(Train)} 
& \makecell{Cross-Database\\(Validation)} 
& \makecell{Cross-Database\\(Test)} 
& \makecell{Two-Session\\Cross-Database\\(Train)} 
& \makecell{Two-Session\\Cross-Database\\(Test)} \\
\midrule
CASIA-PalmprintV1 \cite{casiapalmprintimagedatabase}  & 2746/0 & 0/2756 & 0/0 & 0/0 & 0/0 & 0/2756 & 0/0 & 0/0 & 0/0 \\ 
\midrule
COEP \cite{coeppalmprintdatabase}  & 0/0 & 0/0 & 0/0 & 0/0 & 0/0 & 0/1305 & 0/0 & 0/0 & 0/0 \\ 
\midrule
Tongji Contactless Palmprint Database \cite{tongjicontactlesspalmprintdataset}  & 0/0 & 0/0 & 0/0 & 0/0 & 0/0 & 0/6000 & 0/0 & 0/0 & 0/0 \\ 
\midrule
IITD Palmprint V1 \cite{iitdelhitouchlesspalmprintdatabaseversion}  & 1150/0 & 0/1300 & 0/0 & 0/0 & 0/0 & 0/0 & 0/1300 & 0/0 & 0/0 \\ 
\midrule
PolyU-IITD \cite{polyuiitdcontactlesspalmprintimagesdatabaseversion}  & 6000/0 & 0/6000 & 0/0 & 0/0 & 0/0 & 0/0 & 0/6000 & 0/0 & 0/0 \\ 
\midrule
MPD \cite{palmprintverificationsmartphonesdatabase,palmprintverificationsmartphones2020}  & 0/0 & 0/0 & 2000/0 & 0/4000 & 0/0 & 0/0 & 0/4000 & 0/0 & 0/4000 \\ 
\midrule
K11-hand \cite{11khandsdataset,11khandsgenderrecognitionbiometricidentification2018}  & 0/0 & 0/0 & 0/0 & 0/0 & 0/0 & 0/0 & 0/2813 & 0/0 & 0/0 \\ 
\midrule
BJTU-PalmV2 \\ROI \cite{bjtu_palmv2roihitnistroi, boostingpalmprintidentificationgenderinformationusing2019}  & 1364/0 & 0/1350 & 1364/0 & 0/1350 & 0/0 & 0/0 & 0/1350 & 0/0 & 0/1350 \\ 
\midrule
HIT-NIST \\ROI \cite{bjtu_palmv2roihitnistroi} & 1504/0 & 0/1516 & 1504/0 & 0/1516 & 0/0 & 0/0 & 0/1516 & 0/0 & 0/1516 \\ 
\midrule
GenPalmDB \cite{genpalmcontactlesspalmprintgenerationdiffusionmodels2024} & 0/0 & 0/0 & 0/0 & 0/0 & 76253/0 & 0/0 & 0/0 & 76253/0 & 0/0 \\ 
\midrule
Total & 12764/0 & 0/12922 & 4868/0 & 0/6866 & 76253/0 & 0/10061 & 0/16979 & 76253/0 & 0/6866 \\
\bottomrule
\end{tabular}%
}
\end{table*}
Table \ref{Database Used in Training and Testing Experiments} summarizes all 10 databases used in this work across the evaluated protocols.

The CASIA-PalmprintV1 (CASIA) \cite{casiapalmprintimagedatabase} contains 5502 images from 312 people in both left and right hands. All images are saved in 8-bit gray-level. The model will be trained on the left-hand image and tested on the right-hand image. We only used images from 300 subjects to generate 20,598 genuine and 6,846,422 impostor match scores with all-to-all protocol.

The COEP \cite{coeppalmprintdatabase} contains 1306 images from 167 people. All the images are 1600 $\times$ 1200 pixels in resolution and captured by a digital camera.

The Tongji Contactless Palmprint Database \cite{tongjicontactlesspalmprintdataset} contains 12,000 images captured from 300 individuals. Also, the database captures the image in two different phases and divides them into section 1 and section 2.

The IITD Palmprint V1 (IITD) \cite{iitdelhitouchlesspalmprintdatabaseversion} contains 2601 images from 230 different subjects which provide both left and right hand images. All images are of 1600 $\times$ 1200 pixels size. Training is performed on the left-hand image, and while the test is conducted on the right-hand image. This database also provides the ROI image that were directly used in our experiment. Also, each subject contains 5 or 6 images, and we only selected the first 5 images for each subject in our experiments. The IITD dataset with the all-to-all protocol generates 6,100 genuine and 1,682,600 impostor match scores.

The PolyU-IITD dataset \cite{polyuiitdcontactlesspalmprintimagesdatabaseversion} provides images from 611 different subjects, with 12,220 images of both left and right hands. In our experiment, we only use first 600 subjects' images, each subject contains 10 images. Therefore, we use 6,000 images for network training and 6,000 images from the other hand for test evaluations under the all-to-all protocol, which generates 54,000 genuine and 35,940,000 impostor match scores.

The MPD Database  \cite{palmprintverificationsmartphonesdatabase,palmprintverificationsmartphones2020} contains 16000 images from 200 different subjects using their left and right hands. Images were captured from different mobile devices, including Huawei (H) or Xiaomi (M), under various backgrounds and illuminations. Also, it acquired image in 2 sessions and under different phases. To evaluate the cross-session and cross-sensor performance, the test set is partitioned into HM and MH as two different evaluations. The HM protocol trains all the models using the left-hand images from H device in session 1 and tests all the model performance using the right-hand images from H device in session 1 as a gallery set and the M device in session 2 as a probe set. Similarly, the MH trains the models using the left-hand images from M device in session 1 and tests all models performance using the right-hand images from M device in session 1 as a gallery set and the H device in session 2 as a probe set. Since this test or the performance evaluation is the most challenging, containing the cross-sensor and cross-session, we therefore firstly pre-train the models using the GenPalmDB dataset \cite{genpalmcontactlesspalmprintgenerationdiffusionmodels2024}. To be more specific, the HM or MH experiment, a total of 2000 left-hand images were used for training, and 2000+2000 images from two different devices were used for testing, following a two-session protocol. Also, the first session's images as gallery set and the second session's as probe set in testing. In this protocol, each probe will match with all the gallery, and each subject will only choose the highest score for the respective identity, generating a total of 2,000 genuine and 3,998,000 match scores.

The K11-hand database \cite{11khandsdataset,11khandsgenderrecognitionbiometricidentification2018} contains 11076 image with both left and right, dorsal and palmar hands acquired from 190 different subjects. After filtering out the dorsal hand image, the number of palm images is 5396. The cross-dataset performance evaluation, using all-to-all protocol, generates 56,254 genuine and 7,853,902 imposter match scores.

The BJTU-PalmV2 ROI (BJTU) \cite{bjtu_palmv2roihitnistroi, boostingpalmprintidentificationgenderinformationusing2019} dataset acquired images from indoor and outdoor environments using different smartphone, including the iPhone 6, Nexus 6P, Huawei Mate 8, Nubia Z9, and Xiaomi Redmi 1S. It is a multi-sensor and  two-session databases, therefore two-session match protocols were  used in our experiments, i.e. training uses all images from the both sessions of the left-hands. Unlike the MPD, which only used one session of a left-hand image, BJTU one session of a left-hand only 671 images, which is too small. For the performance evaluation, the first session right-hand images are used as the gallery while the second session right-hand images are used as the probe. Therefore, our experiments finally generated 660 genuine and 441,540 impostor scores. Since it's a multi-sensor and cross-session evaluation, our models were pre-trained using synthesized palm images \cite{genpalmcontactlesspalmprintgenerationdiffusionmodels2024}.

The HIT-NIST-V1 ROI (HIT) \cite{bjtu_palmv2roihitnistroi} acquired images from indoor and outdoor environment using mobile devices such as the Meizu 16S, Huawei Nova5 Pro, Huawei Mate8, iPhone 6, and Xiaomi Redmi 1S. Similar to the BJTU,  HIT is also a two-session and multi-sensor databases and one session left-hand image only contains 760 images. Therefore our experiments used both two sessions left-hand images for the training and all the models were firstly pre-trained using the synthesized images dataset \cite{genpalmcontactlesspalmprintgenerationdiffusionmodels2024}. In the testing, only the right-hand images were used. i.e. first session as the gallery and the second session as the probe. These experiments generated 750 genuine and 573,750 impostor scores.

GenPalmDB  \cite{genpalmcontactlesspalmprintgenerationdiffusionmodels2024} unlike other types of databases, many palm databases are small, and some testing protocols, such as the paper \cite{3dfeaturedescriptorrecoveredsingle2d2016,moreaccuratematchingcontactlesspalmprintimages2019} protocol, cannot perform well in large parameter models. The paper \cite{genpalmcontactlesspalmprintgenerationdiffusionmodels2024} proposes GanPalmDB, a large palmprint database generated by AI, and demonstrates that the database can enhance model performance on cross-databases. This paper cross-database experiment will utilize GanPalmDB as the pre-training method to address the limitations of the palm database size. 
\begin{figure*}[ht]
    \centering
    \subfloat[IITD]{\includegraphics[width=0.30\linewidth]{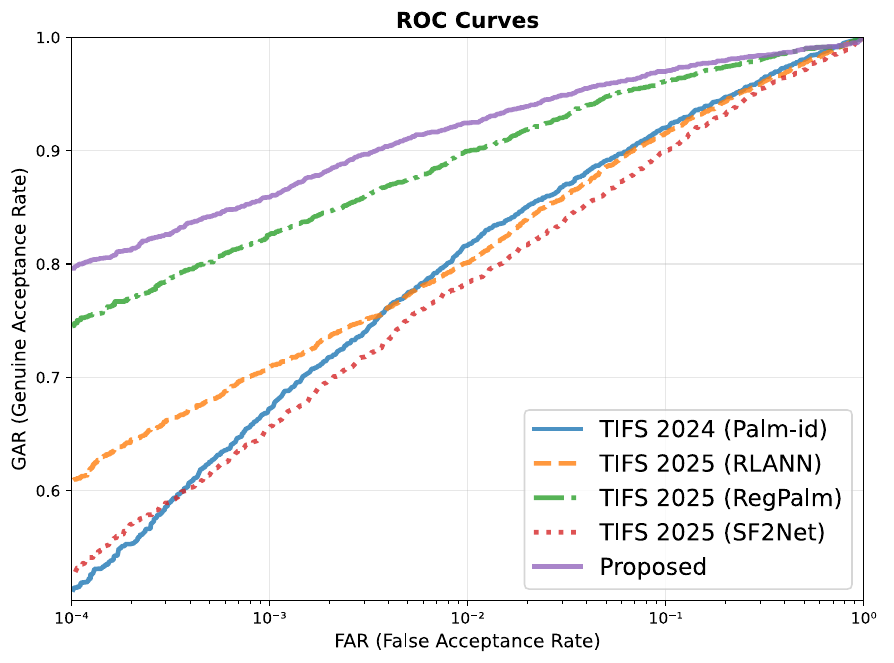}%
    \label{}}
    \hfill %
    \subfloat[BJTU]{\includegraphics[width=0.30\linewidth]{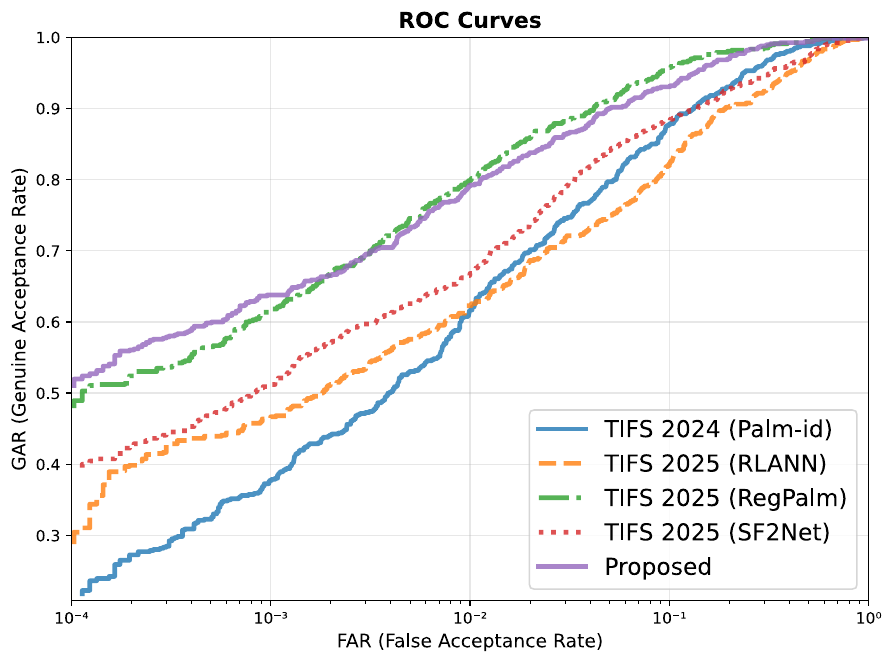}%
    \label{}}
    \hfill %
    \subfloat[HIT]{\includegraphics[width=0.30\linewidth]{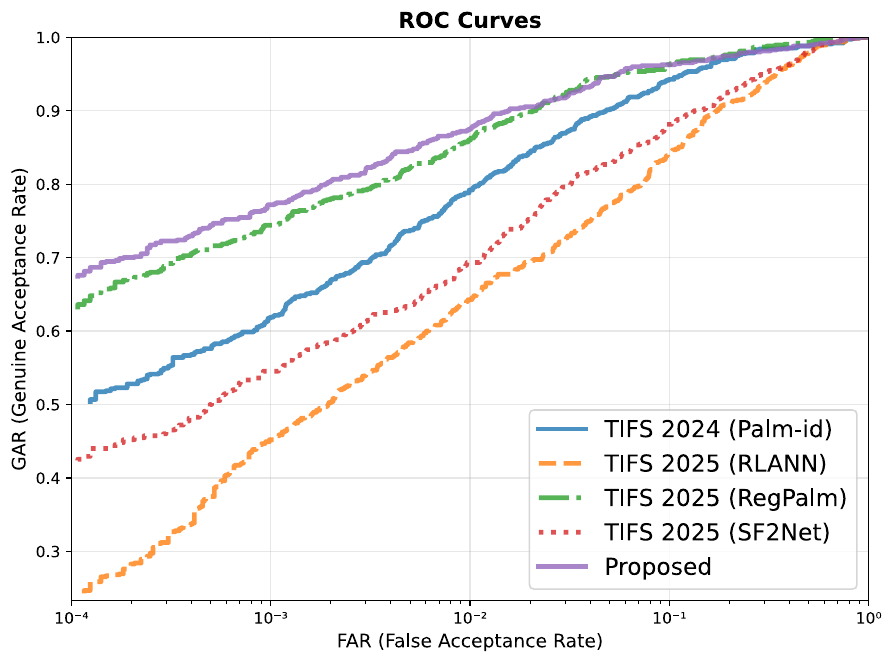}%
    \label{}}
    
    \subfloat[MPD MH]{\includegraphics[width=0.30\linewidth]{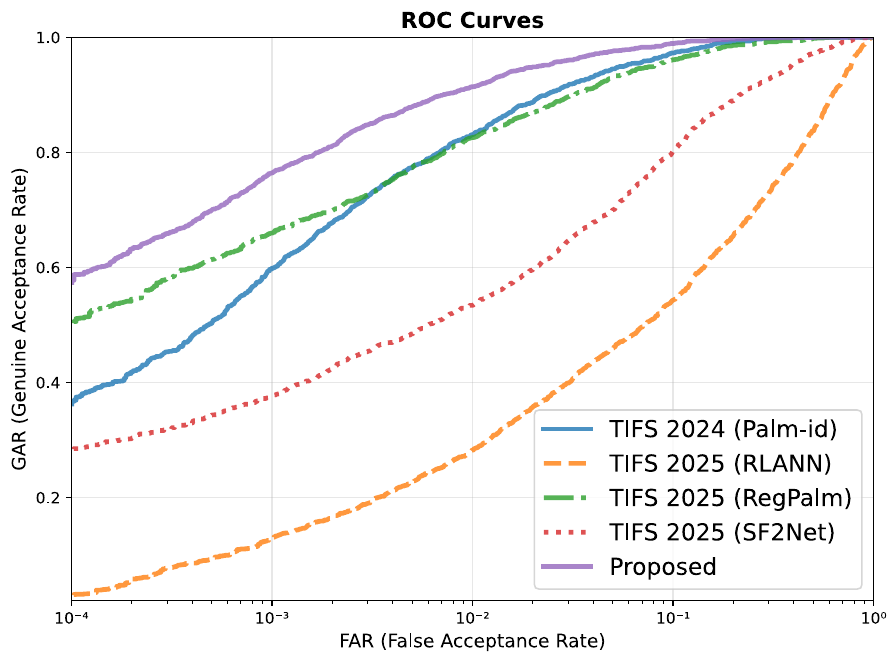}%
    \label{}}
    \hfill %
    \subfloat[PolyU-IITD]{\includegraphics[width=0.30\linewidth]{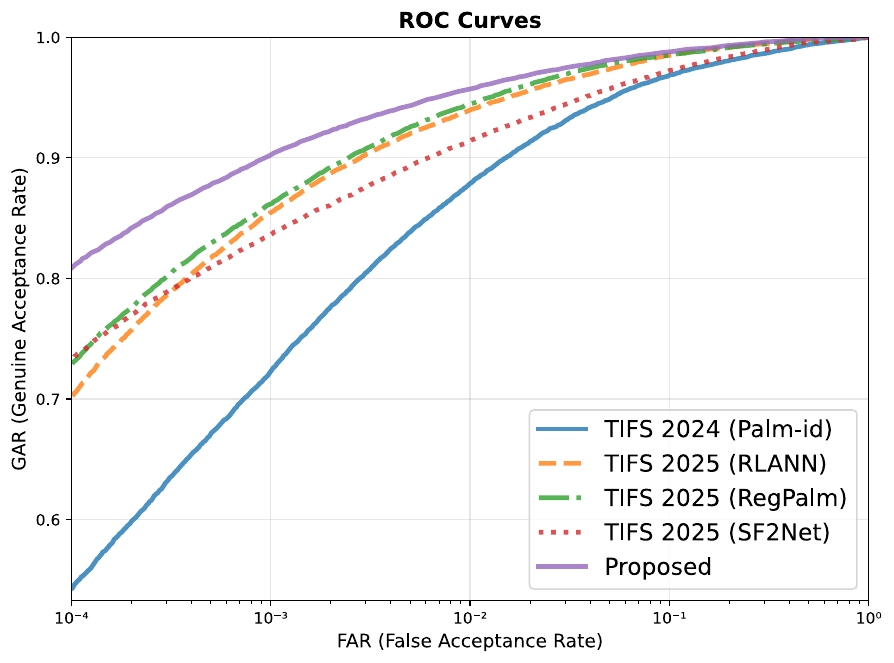}%
    \label{}}
    \hfill %
    \subfloat[K11-Hand]{\includegraphics[width=0.30\linewidth]{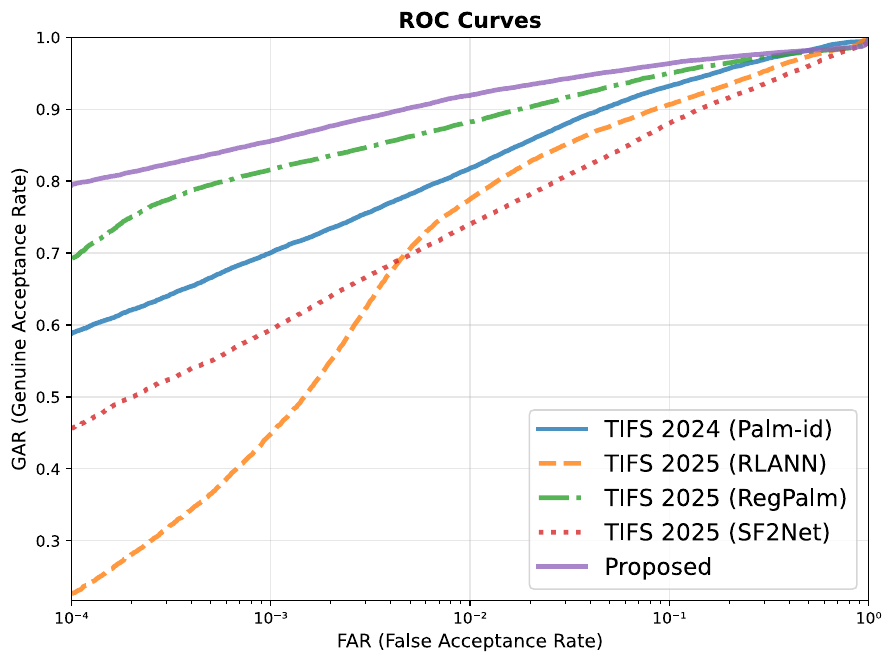}%
    \label{}}
    
    \caption{Comparative results for the verification performance using \textit{cross-dataset} evaluations on different public datasets}
    \label{fig:cross_database_ROC}
\end{figure*}

\begin{table*}[!ht]
\centering
\caption{Comparative summary from open set protocol on \textit{cross-dataset} performance evaluations.}
\label{tab:cross_database_ROC}
\resizebox{\textwidth}{!}{%
\begin{tabular}{l ccc ccc ccc}
\toprule
\multirow{2}{*}{Algorithm}
  & \multicolumn{3}{c}{IITD \cite{iitdelhitouchlesspalmprintdatabaseversion}}
  & \multicolumn{3}{c}{BJTU \cite{bjtu_palmv2roihitnistroi}}
  & \multicolumn{3}{c}{HIT \cite{bjtu_palmv2roihitnistroi}} \\
\cmidrule(lr){2-4} \cmidrule(lr){5-7} \cmidrule(lr){8-10}
  & EER & \makecell{GAR@\\FAR=$10^{-3}$} & \makecell{GAR@\\FAR=$10^{-4}$}
  & EER & \makecell{GAR@\\FAR=$10^{-3}$} & \makecell{GAR@\\FAR=$10^{-4}$}
  & EER & \makecell{GAR@\\FAR=$10^{-3}$} & \makecell{GAR@\\FAR=$10^{-4}$} \\

TIFS 2024  \cite{mobilecontactlesspalmprintrecognitionusemultiscale2024} (Palm-id) & 8.59\%  & 67.25\% & 51.28\% & 11.07\% & 37.73\% & 21.82\% & 7.60\%  & 61.87\% & 50.40\% \\
TIFS 2025 \cite{jointfingervalleypointsfreeroidetection2025} (RLANN) & 8.92\%  & 70.85\% & 60.92\% & 13.62\% & 46.52\% & 28.79\% & 13.16\% & 45.20\% & 24.27\% \\
TIFS 2025 \cite{regpalmlargescaleopensetpalmprintrecognitionreducing2025} (RegPalm)& 5.18\%  & 82.59\% & 74.49\% & 6.62\%  & 61.36\% & 47.88\% & 5.28\%  & 74.40\% & 62.93\% \\
TIFS 2025 \cite{sf2netsequencefeaturefusionnetworkpalmprint2025}(SF2Net) & 9.97\%  & 65.54\% & 52.75\% & 11.08\% & 51.21\% & 39.55\% & 11.18\% & 54.53\% & 42.40\% \\
Proposed & 4.36\%  & \textbf{85.90\%} & \textbf{79.61\%} & 7.73\%  & \textbf{63.64\%} & \textbf{51.06\%} & 5.33\%  & \textbf{77.20\%} & \textbf{67.47\%} \\
\midrule
\multirow{2}{*}{Algorithm}
  & \multicolumn{3}{c}{MPD MH \cite{palmprintverificationsmartphonesdatabase}}
  & \multicolumn{3}{c}{PolyU-IITD \cite{polyuiitdcontactlesspalmprintimagesdatabaseversion}}
  & \multicolumn{3}{c}{K11-Hand \cite{11khandsdataset}} \\
\cmidrule(lr){2-4} \cmidrule(lr){5-7} \cmidrule(lr){8-10}
  & EER & \makecell{GAR@\\FAR=$10^{-3}$} & \makecell{GAR@\\FAR=$10^{-4}$}
  & EER & \makecell{GAR@\\FAR=$10^{-3}$} & \makecell{GAR@\\FAR=$10^{-4}$}
  & EER & \makecell{GAR@\\FAR=$10^{-3}$} & \makecell{GAR@\\FAR=$10^{-4}$} \\
TIFS 2024 \cite{mobilecontactlesspalmprintrecognitionusemultiscale2024} (Palm-id) & 5.25\%  & 59.70\% & 36.25\% & 5.07\%  & 72.29\% & 54.24\% & 7.71\%  & 70.04\% & 58.84\% \\
TIFS 2025 \cite{jointfingervalleypointsfreeroidetection2025} (RLANN) & 28.14\% & 13.10\% & 3.05\%  & 3.35\%  & 85.45\% & 70.16\% & 9.54\%  & 44.82\% & 22.54\% \\
TIFS 2025 \cite{regpalmlargescaleopensetpalmprintrecognitionreducing2025} (RegPalm) & 6.11\%  & 65.95\% & 50.30\% & 3.04\%  & 86.16\% & 72.89\% & 6.30\%  & 81.58\% & 69.24\% \\
TIFS 2025 \cite{sf2netsequencefeaturefusionnetworkpalmprint2025}(SF2Net) & 14.25\% & 37.55\% & 28.35\% & 4.50\%  & 83.64\% & 73.36\% & 11.26\% & 59.31\% & 45.51\% \\
Proposed & 3.48\%  & \textbf{76.40\%} & \textbf{57.35\%} & 2.70\%  & \textbf{90.25\%} & \textbf{80.87\%} & 4.86\%  & \textbf{85.57\%} & \textbf{79.51\%} \\
\bottomrule
\end{tabular}%
}
\end{table*}
\begin{figure*}[t]
    \centering
    \subfloat[IITD]{\includegraphics[width=2 in]{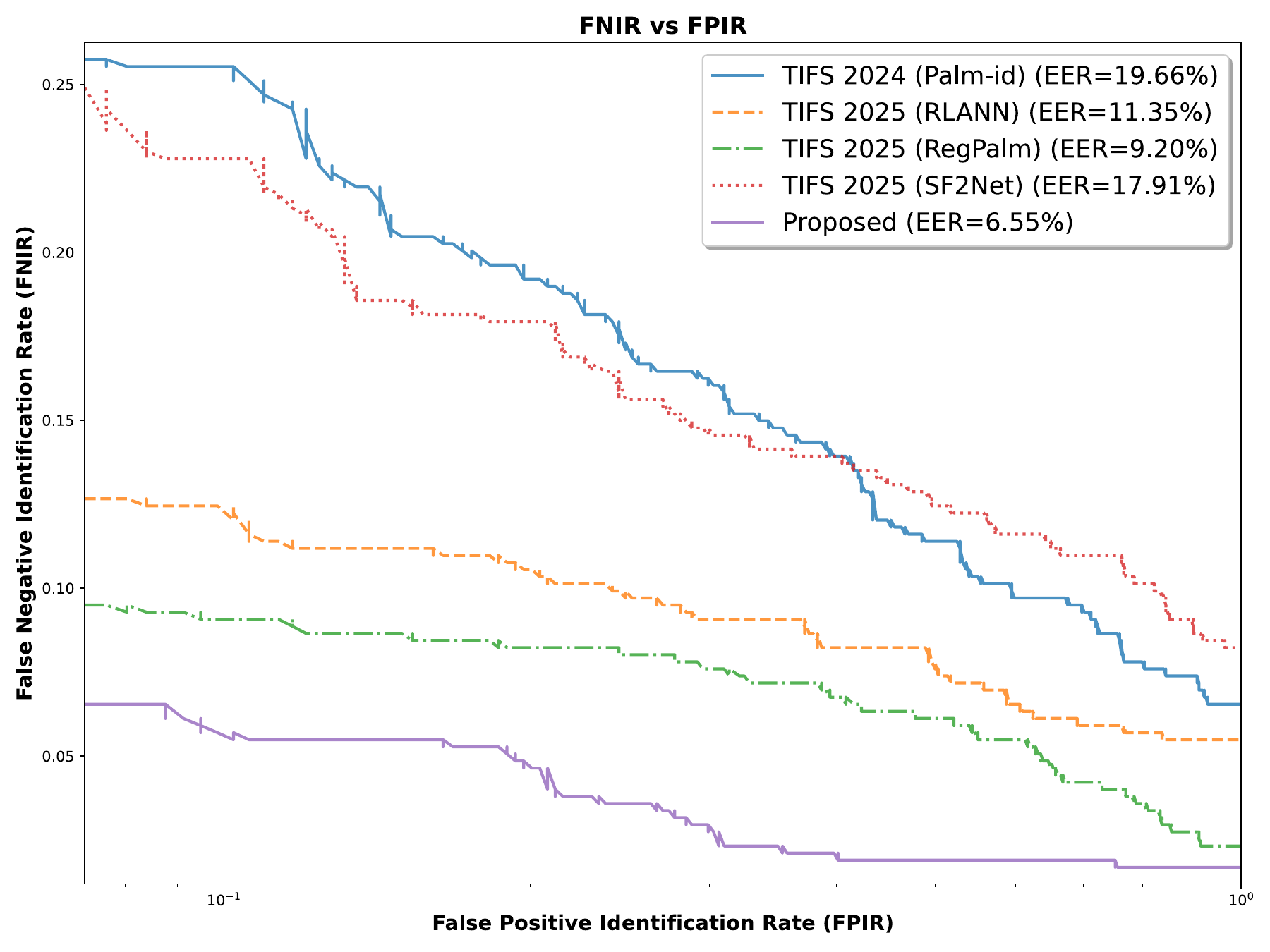}%
    \label{}}
    \hfill %
    \subfloat[BJTU]{\includegraphics[width=2 in]{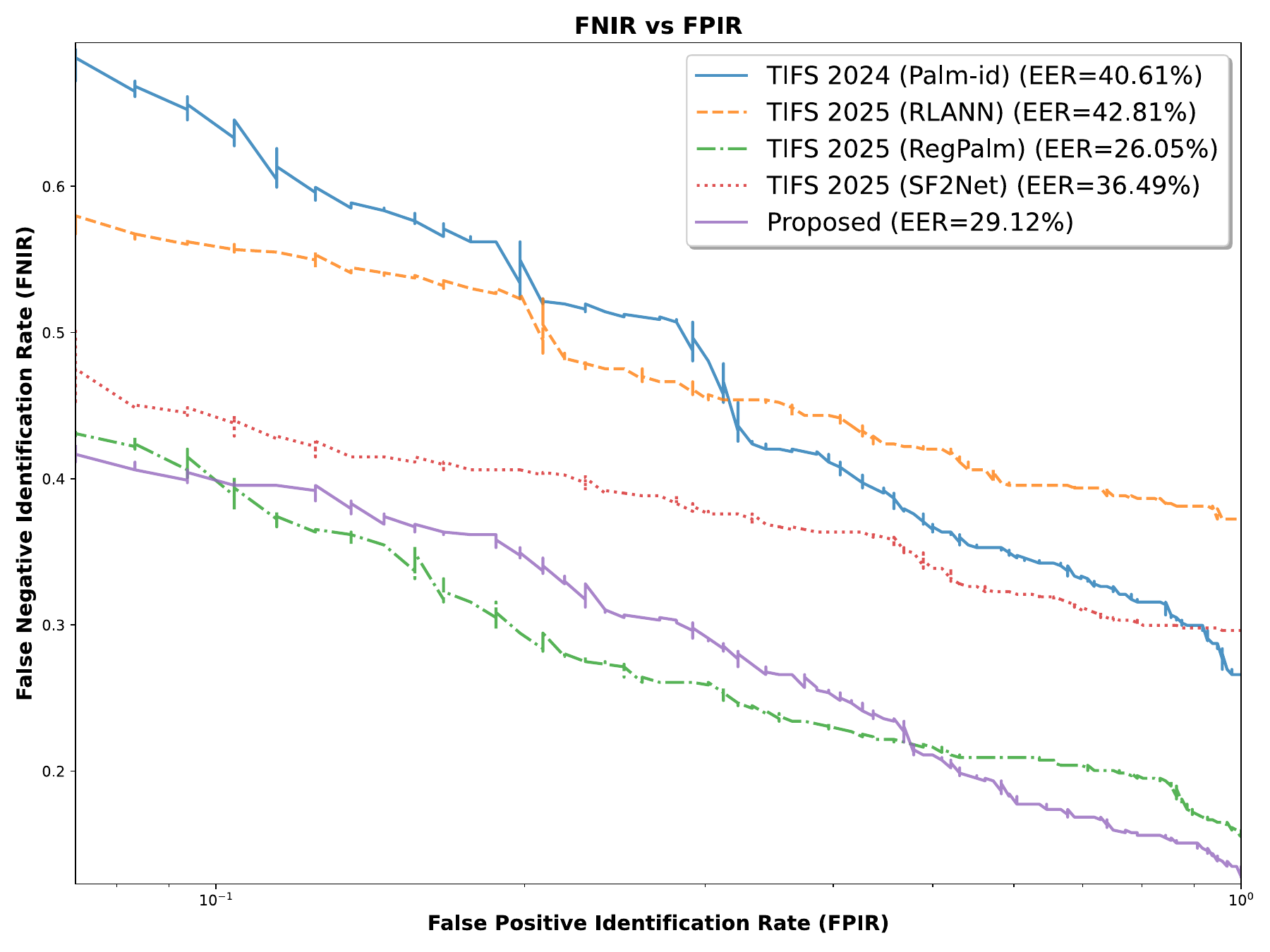}%
    \label{}}
    \hfill %
    \subfloat[HIT]{\includegraphics[width=2 in]{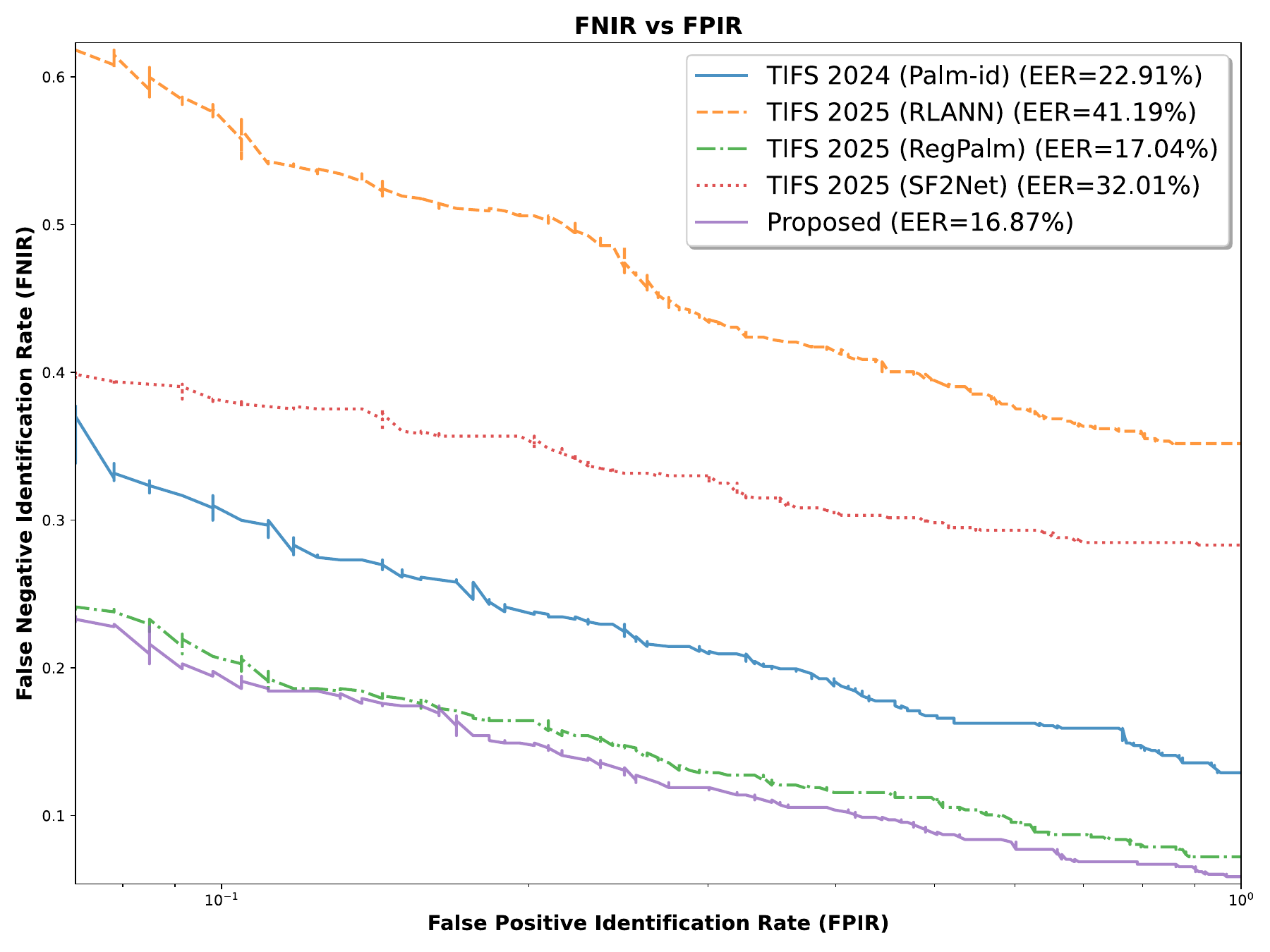}%
    \label{}}
    
    \subfloat[MPD MH]{\includegraphics[width=2 in]{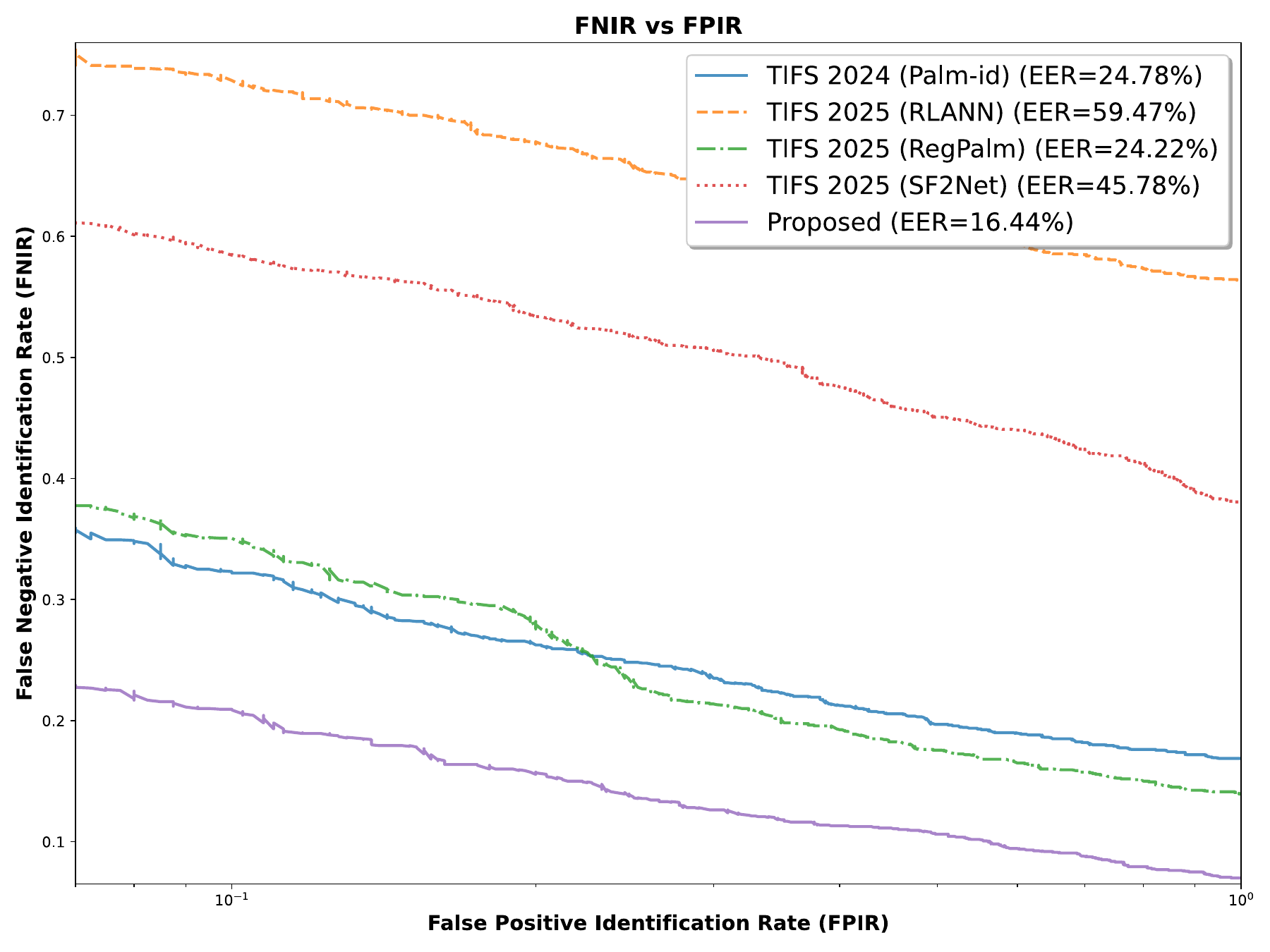}%
    \label{}}
    \hfill %
    \subfloat[PolyU-IITD]{\includegraphics[width=2 in]{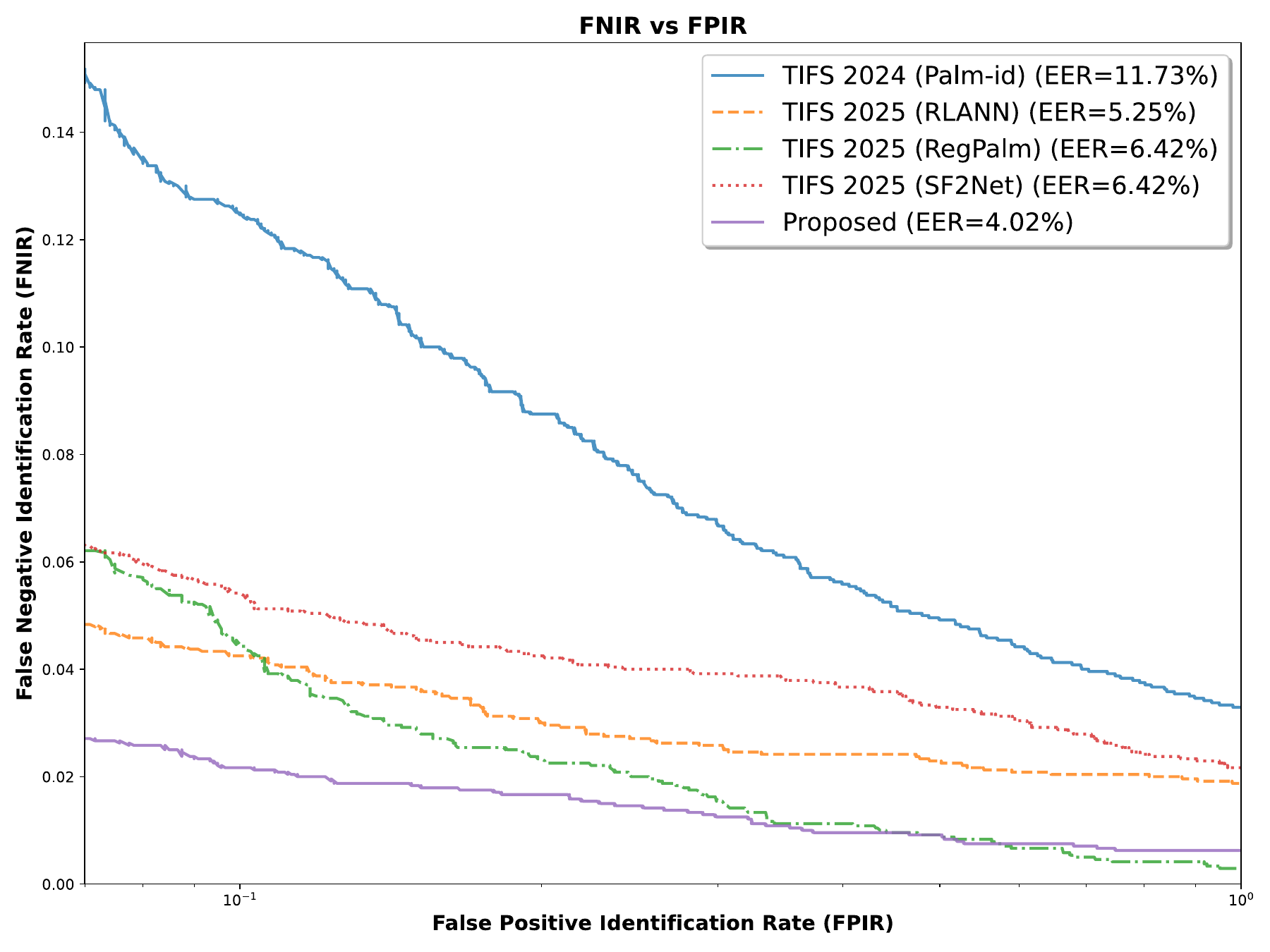}%
    \label{}}
    \hfill %
    \subfloat[K11-Hand]{\includegraphics[width=2 in]{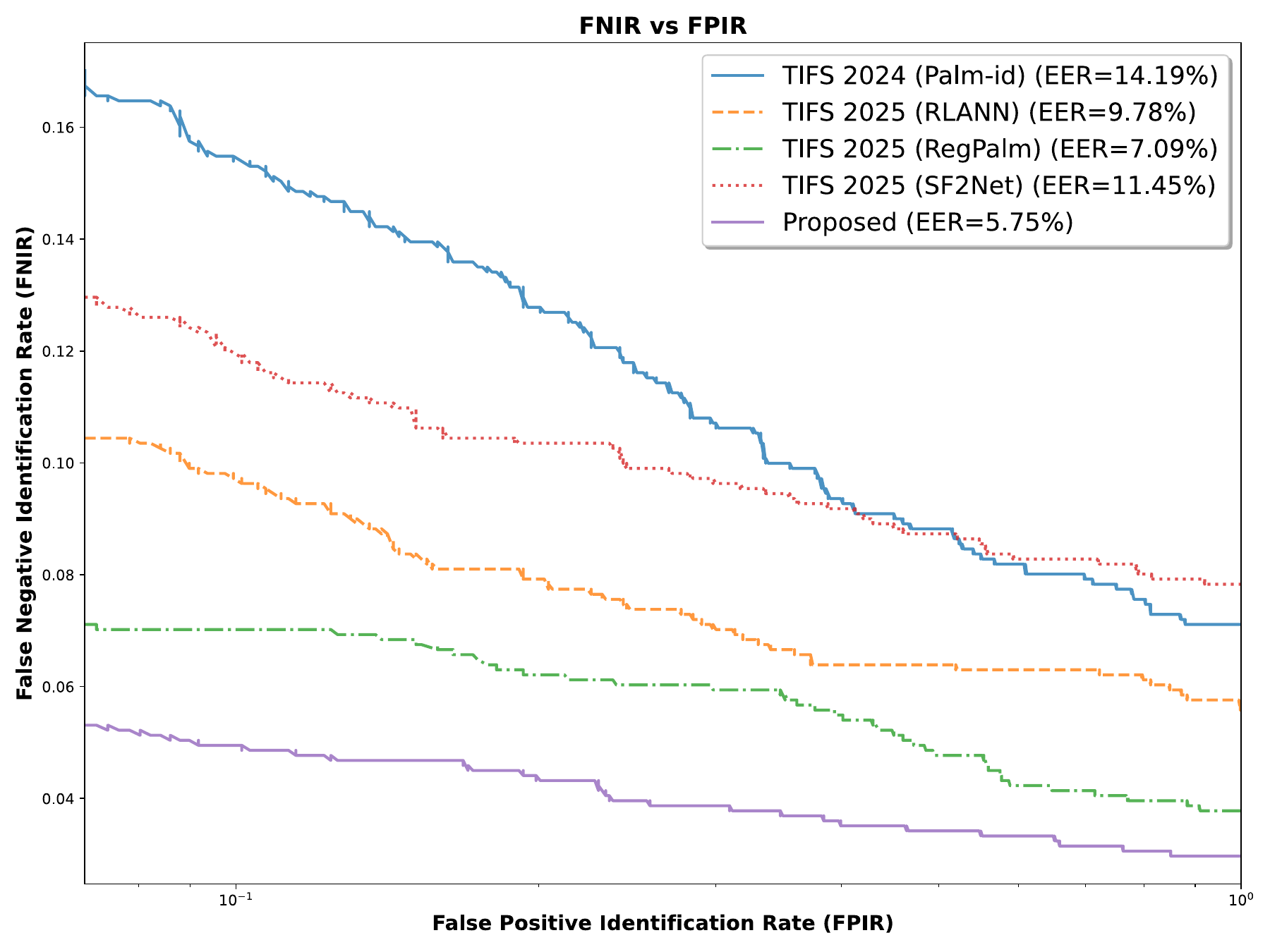}%
    \label{}}

    \caption{Comparative open-set performance results using FPIR Vs FNIR plots for \textit{cross-dataset} performance evaluation}
    \label{fig:cross_database_FPIR_FNIR}
\end{figure*}

\setcellgapes{2pt}
\makegapedcells  
\begin{table*}[t!]
\centering
\caption{Summary of comparative results from open-set performance using FNIR values for different FPIR}
\label{tab:all_results}
\resizebox{0.95\textwidth}{!}{%
    \begin{tabular}{l cc cc cc}
    \toprule
    \multirow{2}{*}{Algorithm}
      & \multicolumn{2}{c}{IITD \cite{iitdelhitouchlesspalmprintdatabaseversion}}
      & \multicolumn{2}{c}{BJTU \cite{bjtu_palmv2roihitnistroi}}
      & \multicolumn{2}{c}{HIT \cite{bjtu_palmv2roihitnistroi}} \\
    \cmidrule(lr){2-3} \cmidrule(lr){4-5} \cmidrule(lr){6-7}
      & \makecell{FNIR@\\FPIR = $10^{0}$} & \makecell{FNIR@\\FPIR = $10^{-1}$}
      & \makecell{FNIR@\\FPIR = $10^{0}$} & \makecell{FNIR@\\FPIR = $10^{-1}$}
      & \makecell{FNIR@\\FPIR = $10^{0}$} & \makecell{FNIR@\\FPIR = $10^{-1}$} \\
    TIFS 2024 \cite{mobilecontactlesspalmprintrecognitionusemultiscale2024} (Palm-id) & 6.54\%  & 25.53\% & 26.60\% & 64.33\% & 12.90\% & 29.98\% \\
    TIFS 2025 \cite{jointfingervalleypointsfreeroidetection2025} (RLANN) & 5.49\%  & 12.28\% & 37.23\% & 55.89\% & 35.18\% & 57.29\% \\
    TIFS 2025 \cite{regpalmlargescaleopensetpalmprintrecognitionreducing2025} (RegPalm) & 3.16\%  & 7.93\% & 15.43\% & \textbf{39.89\%} & 7.20\% & 20.67\% \\
    TIFS 2025 \cite{sf2netsequencefeaturefusionnetworkpalmprint2025}(SF2Net) & 8.23\%  & 22.78\% & 29.61\% & 44.22\% & 28.31\% & 38.09\% \\
    Proposed & \textbf{1.69\%}  & \textbf{5.61\%} & \textbf{12.77\%} & \textbf{39.89\%} & \textbf{5.86\%} & \textbf{19.41\%} \\
    \midrule
    \multirow{2}{*}{Algorithm}
      & \multicolumn{2}{c}{MPD MH \cite{palmprintverificationsmartphonesdatabase}}
      & \multicolumn{2}{c}{PolyU-IITD \cite{polyuiitdcontactlesspalmprintimagesdatabaseversion}}
      & \multicolumn{2}{c}{K11-Hand \cite{11khandsdataset}} \\
    \cmidrule(lr){2-3} \cmidrule(lr){4-5} \cmidrule(lr){6-7}
      & \makecell{FNIR@\\FPIR = $10^{0}$} & \makecell{FNIR@\\FPIR = $10^{-1}$}
      & \makecell{FNIR@\\FPIR = $10^{0}$} & \makecell{FNIR@\\FPIR = $10^{-1}$}
      & \makecell{FNIR@\\FPIR = $10^{0}$} & \makecell{FNIR@\\FPIR = $10^{-1}$} \\
    TIFS 2024 \cite{mobilecontactlesspalmprintrecognitionusemultiscale2024} (Palm-id) & 16.88\% & 32.19\% & 3.29\% & 12.46\% & 7.11\% & 15.45\% \\
    TIFS 2025 \cite{jointfingervalleypointsfreeroidetection2025} (RLANN) & 56.37\% & 72.88\% & 1.87\% & 4.25\% & 5.58\% & 9.69\% \\
    TIFS 2025 \cite{regpalmlargescaleopensetpalmprintrecognitionreducing2025} (RegPalm) & 13.94\% & 35.06\% & \textbf{0.29\%} & 4.46\% & 3.78\% & 7.02\% \\
    TIFS 2025 \cite{sf2netsequencefeaturefusionnetworkpalmprint2025}(SF2Net) & 38.00\% & 58.44\% & 2.17\% & 5.42\% & 7.83\% & 11.94\% \\
    Proposed & \textbf{7.00\%} & \textbf{20.87\%} & 0.63\% & \textbf{2.17\%} & \textbf{2.97\%} & \textbf{4.92\%} \\
    \bottomrule
    \end{tabular}

}
\end{table*}
\begin{figure*}[t]
    \centering
    \subfloat[IITD]{\includegraphics[width=0.30\linewidth]{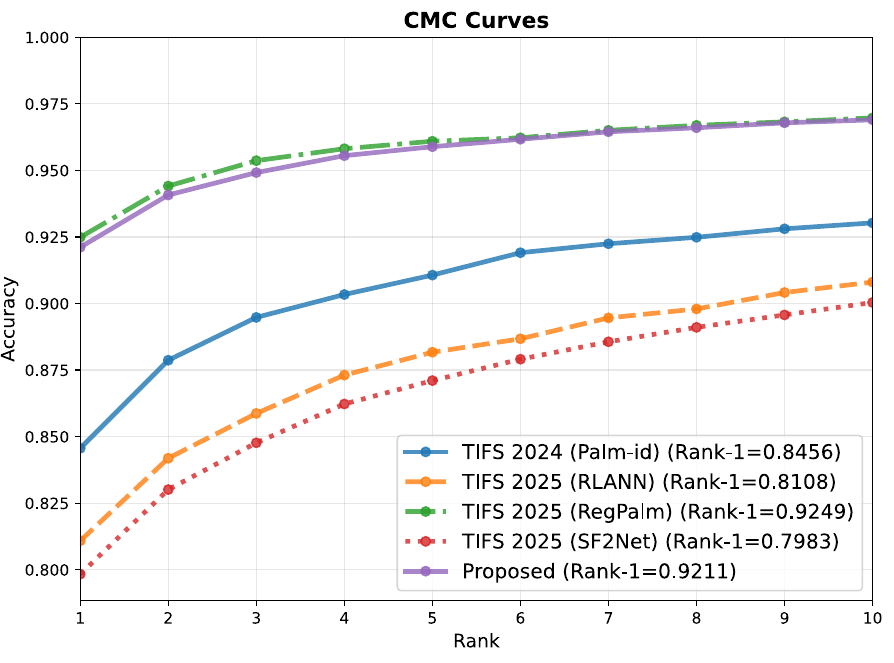}%
    \label{}}
    \hfill %
    \subfloat[BJTU]{\includegraphics[width=0.30\linewidth]{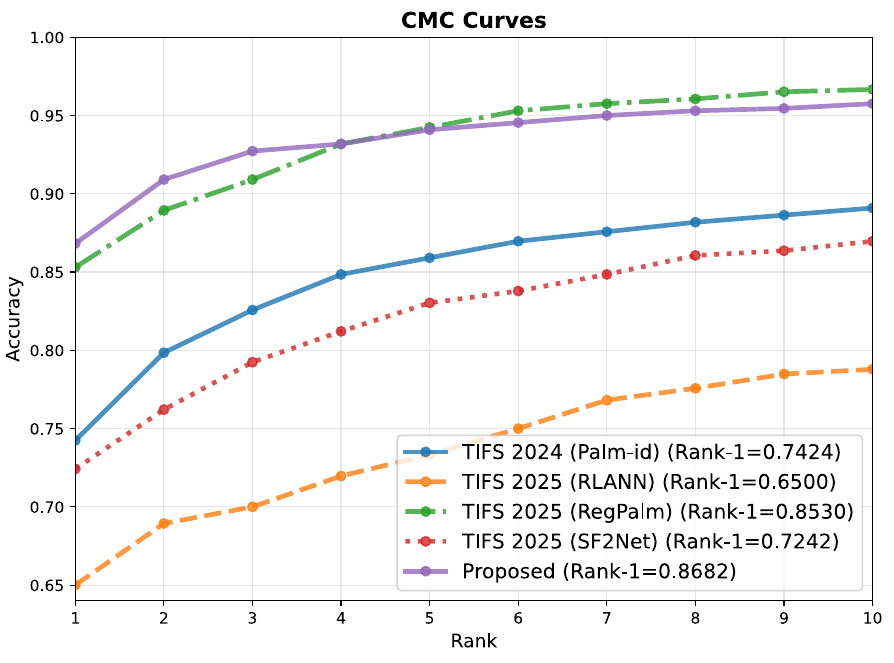}%
    \label{}}
    \hfill %
    \subfloat[HIT]{\includegraphics[width=0.30\linewidth]{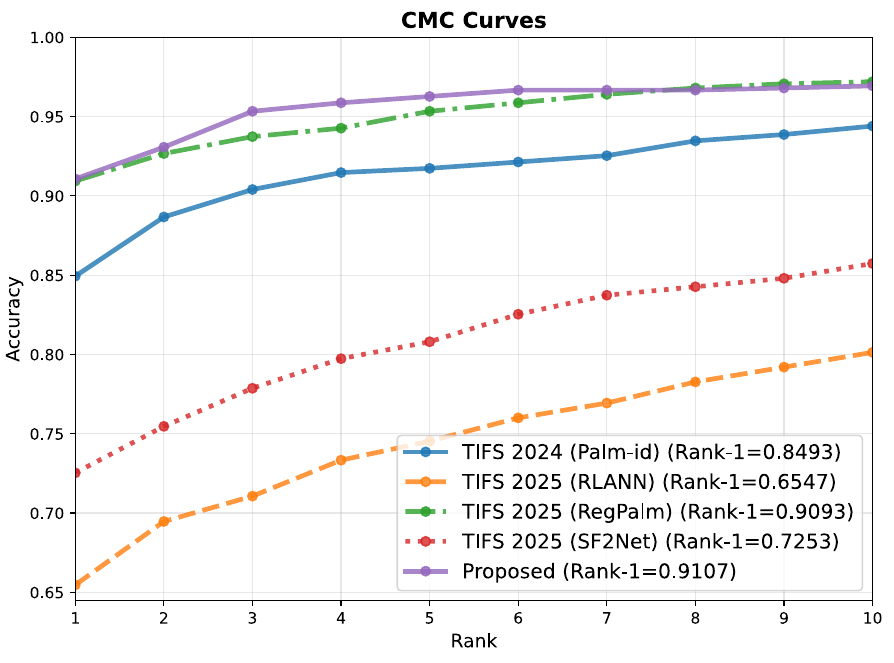}%
    \label{}}
    
    \subfloat[MPD MH]{\includegraphics[width=0.30\linewidth]{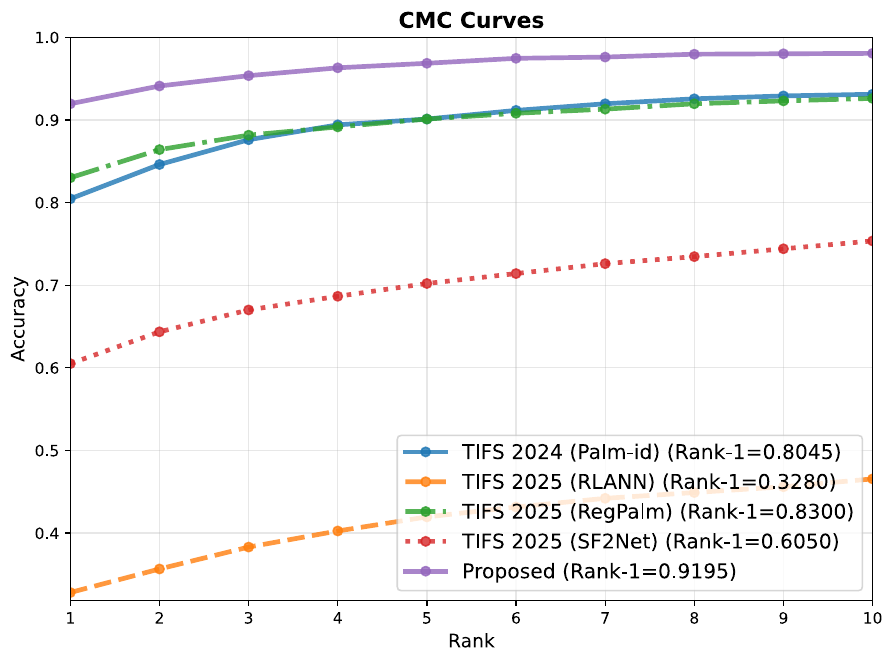}%
    \label{}}
    \hfill %
    \subfloat[PolyU-IITD]{\includegraphics[width=0.30\linewidth]{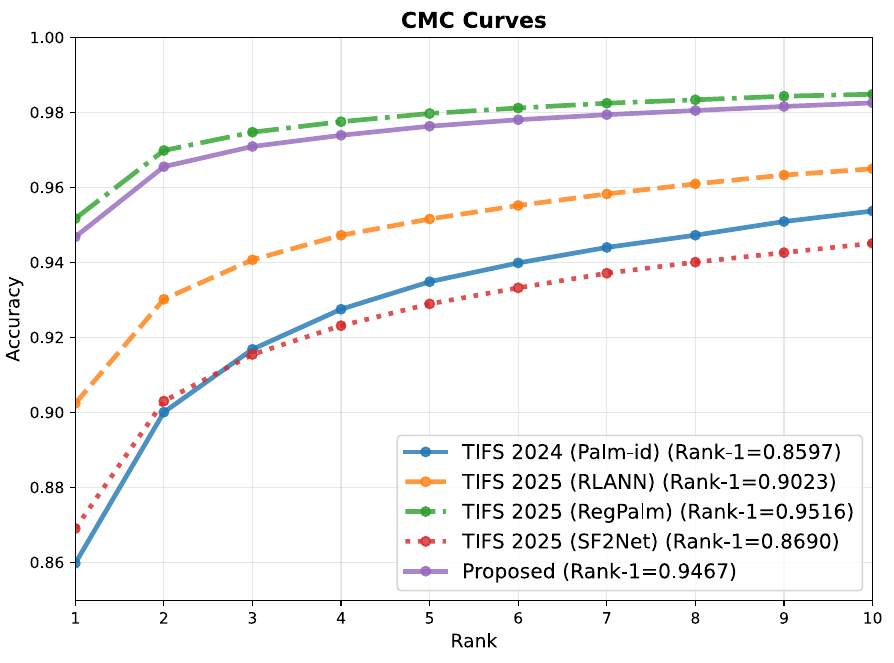}%
    \label{}}
    \hfill %
    \subfloat[K11-Hand]{\includegraphics[width=0.30\linewidth]{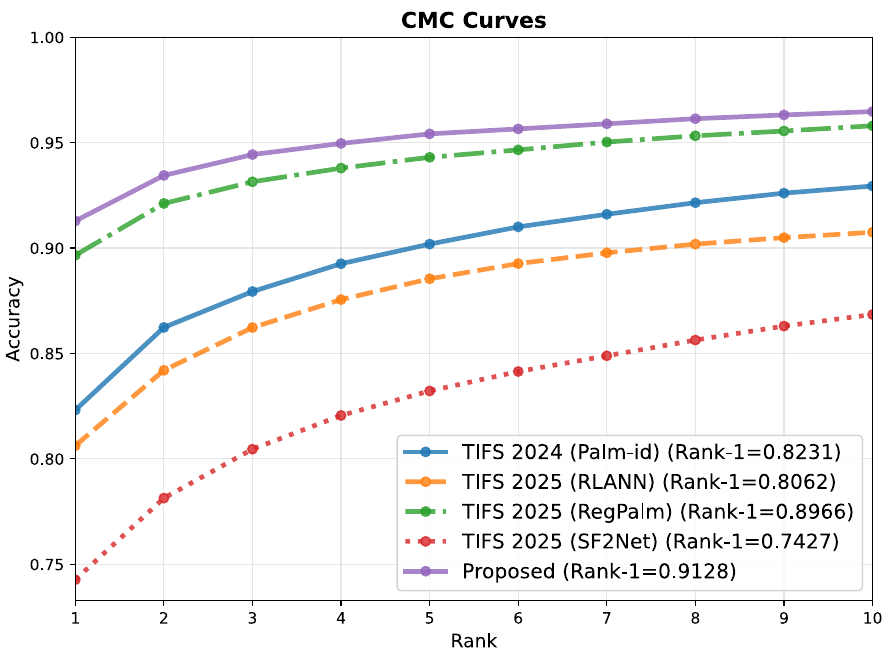}%
    \label{}}
    
    \caption{Comparative CMC plots for different databases using \textit{cross-database} performance evaluation.}
    \label{fig:cross_database_CMC}
\end{figure*}
\begin{table*}[t]
\centering
\caption{Summary of comparative rank-one accuracy on different datasets for \textit{cross-dataset} evaluation.}
\label{tab:cross_database_CMC}
\small
\centering
\begin{tabular}{l c c c c c c}
\toprule
\multirow{1}{*}{Algorithm}
  & \multicolumn{1}{c}{IITD\cite{iitdelhitouchlesspalmprintdatabaseversion}}
  & \multicolumn{1}{c}{BJTU\cite{bjtu_palmv2roihitnistroi}}
  & \multicolumn{1}{c}{HIT\cite{bjtu_palmv2roihitnistroi}}
  & \multicolumn{1}{c}{MPD MH\cite{palmprintverificationsmartphonesdatabase}} 
  & \multicolumn{1}{c}{PolyU-IITD\cite{polyuiitdcontactlesspalmprintimagesdatabaseversion}}
  & \multicolumn{1}{c}{K11-Hand\cite{11khandsdataset}}\\
\cmidrule(lr){1-7} 
TIFS 2024 \cite{mobilecontactlesspalmprintrecognitionusemultiscale2024} (Palm-id) & 84.56\% & 74.24\% & 84.93\% & 80.45\% & 85.97\% & 82.31\% \\

TIFS 2025 \cite{jointfingervalleypointsfreeroidetection2025} (RLANN) & 81.08\% & 65.00\% & 65.47\% & 32.80\% & 90.23\% & 80.62\% \\

TIFS 2025 \cite{regpalmlargescaleopensetpalmprintrecognitionreducing2025} (RegPalm) & \textbf{92.49\%} & 85.30\% & 90.93\% & 83.00\% & \textbf{95.16\%} & 89.66\% \\

TIFS 2025 \cite{sf2netsequencefeaturefusionnetworkpalmprint2025}(SF2Net) & 79.83\% & 72.42\% & 72.53\% & 60.50\% & 86.90\% & 74.72\% \\

Proposed & 92.11\% & \textbf{86.82\%} & \textbf{91.07\%} & \textbf{91.95\%} & 94.67\% & \textbf{91.28\%} \\

\bottomrule
\end{tabular}%

\end{table*}
\begin{table*}[t]

\caption{Comparative time complexity performance evaluation results.}
\label{tab:Comparative Time Complexity Evaluation}
\small
\centering
\begin{tabular}{l cccc}
\toprule
\multirow{1}{*}{Algorithm}
  & \multicolumn{1}{c}{Inference Time (ms)}
  & \multicolumn{1}{c}{Mobile Inference Time(ms)}
  & \multicolumn{1}{c}{Parameters(M)}
  & \multicolumn{1}{c}{GFLOPs} \\
\cmidrule(lr){1-5} 
TIFS 2024 \cite{mobilecontactlesspalmprintrecognitionusemultiscale2024} (Palm-id) & 8.39 $\pm$ 1.09 & 620 & 47.34 & 3.20 \\
\hline
TIFS 2025 \cite{jointfingervalleypointsfreeroidetection2025} (RLANN) & 8.56 $\pm$ 0.89 & 257 & 46.65 & 1.37 \\
\hline
TIFS 2025 \cite{regpalmlargescaleopensetpalmprintrecognitionreducing2025} (RegPalm) & \textbf{3.50 $\pm$ 0.39} & 212 & \textbf{1.51} & 0.31 \\
\hline
TIFS 2025 \cite{sf2netsequencefeaturefusionnetworkpalmprint2025}(SF2Net) & 6.19 $\pm$ 0.73 & 164 & 69.71 & 0.96 \\
\hline
Proposed & 4.02 $\pm$ 0.46 & \textbf{\makecell{70\\($\downarrow$ 57\%)}} & 3.95 & \textbf{\makecell{0.07\\($\downarrow$ 77\%)}} \\
\bottomrule
\end{tabular}%

\end{table*}

\subsection{Implementation Details}
To enable the model to learn both local and global receptive fields, training is conducted in two stages. First, the model is trained using convolution kernels to develop strong local feature extraction capability. Subsequently, the depth-wise convolution layers are replaced by FCB modules, and the model is fine-tuned to incorporate global receptive field information. During training, the CosFace loss is employed with a scale parameter of 30 and a margin of 0.35. The epochs are set to 120 epochs, the batch size is 32 unless the experiment section is specified, and the SGD optimizer is used with a learning rate of 1e-2, and the weight decay is 5e-4. The learning rate decays by a cosine annealing schedule, and the minimum learning rate is 1e-5. 

\subsection{Evaluation Protocols}
To ensure a fair comparison with SOTA methods, which often use different matching protocols, we evaluated performance under two protocols: all-to-all and two-session. Verification performance was assessed using receiver operating characteristic (ROC) curves and reported in terms of genuine accept rate (GAR) at low false accept rates (FAR), along with the equal error rate (EER). Identification performance was evaluated using cumulative match characteristic (CMC) curves, while open-set performance was measured using false negative identification rate (FNIR) versus false positive identification rate (FPIR) plots.

For evaluating FPIR versus FNIR performance, the first 80\% of subjects were used for enrollment, while the remaining 20\% were considered as unenrolled subjects. This protocol is consistent with earlier studies, including \cite{explainableunprecedentedaccuracymatchingchallengingfinger2025,contactlessbiometricidentificationusing3dfinger2020}. FPIR quantifies the rate at which unenrolled subjects are incorrectly matched to enrolled identities, whereas FNIR quantifies the rate at which enrolled subjects are incorrectly rejected as unenrolled. In this formulation, $\tau$ represents the decision threshold, $N_I$ denotes the total number of impostor attempts, $N_G$ denotes the total number of genuine attempts,  $S_{I,i}$ is the rank-1 impostor score for the i-th search, and $S_(g,i)$ is the genuine score for the i-th search:

\begin{equation}
    FPIR\left(\tau\right)=\frac{1}{N_I}\sum_{i=1}^{N_I}\left(S_{I,i}\geq\tau\right)
\end{equation}
\begin{equation}
    FNIR\left(\tau\right)=\frac{1}{N_G}\sum_{i=1}^{N_G}\left(S_{g,i}<\tau\right)
\end{equation}

\subsubsection{All-to-All Protocol}
This protocol is considered as the most challenging for the  verification task as each of the gallery images are matched with all the probe sets except itself, which can generate all possible genuine and imposter match scores. Its expected to generate more reliable estimate on the performance. This method also used in \cite{moreaccuratematchingcontactlesspalmprintimages2019, mobilecontactlesspalmprintrecognitionusemultiscale2024, contactlessbiometricidentificationusing3dfinger2020}.  

\subsubsection{Two-Session Protocol}
This protocol is only used for the database that are acquired  in two sessions, such as MPD, BJTU, and HIT which is used in \cite{3dfeaturedescriptorrecoveredsingle2d2016, contactlessbiometricidentificationusing3dfinger2020}. The model will only use the first session left hand data for the training, and independent evaluation or test results are reported using the first session right hand palm as the gallery, and the second session right hand palm images as the probe. 

\subsubsection{Baseline Methods}
We selected several recently published methods as the baseline algorithms and these can be categorized in two types, i.e. mobile base and non-mobile base. TIFS 2024 \cite{mobilecontactlesspalmprintrecognitionusemultiscale2024} (Palm-id) is mobile-based, while TIFS 2025 \cite{jointfingervalleypointsfreeroidetection2025} (RLANN), TIFS 2025 \cite{regpalmlargescaleopensetpalmprintrecognitionreducing2025} (RegPalm), and TIFS 2025 \cite{sf2netsequencefeaturefusionnetworkpalmprint2025} (SF2Net) are non-mobile-based.

Reference TIFS 2025 \cite{regpalmlargescaleopensetpalmprintrecognitionreducing2025} for RegPalm and TIFS 2025 \cite{sf2netsequencefeaturefusionnetworkpalmprint2025} for SF2Net have provided their implementations, and therefore, these were directly used in our work. Reference TIFS 2024  \cite{mobilecontactlesspalmprintrecognitionusemultiscale2024} for Palm-id does not provide their code, and therefore, we followed the details provided in this reference and implemented this method for the performance evaluation.  We used the RLANN implementation provided in TIFS 2025 \cite{jointfingervalleypointsfreeroidetection2025} for performance evaluation. To ensure a fair comparison, since \cite{jointfingervalleypointsfreeroidetection2025} lacks detailed information on the pre-training of its released model, all evaluated models across our test protocols were pre-trained using the same large-scale databases, such as \cite{imagenetlargescalevisualrecognitionchallenge2015} and \cite{genpalmcontactlesspalmprintgenerationdiffusionmodels2024}, to maintain consistency and fairness in the evaluation.
\begin{figure*}[t]
\centering
\setlength{\tabcolsep}{1pt} 
\renewcommand{\arraystretch}{0.8} 

\begin{tabular}{c *{7}{c}}
 & \makecell{Original\\Image} 
 & \makecell{Proposed\\Model} 
 & \makecell{MobileNetV3\\Large} 
 & \makecell{TIFS 2024\\(Palm-id)} 
 & \makecell{TIFS 2025\\(RLANN)} 
 & \makecell{TIFS 2025\\(RegPalm)} 
 & \makecell{TIFS 2025\\(SF2Net)} 
\\[2pt]

\multirow{2}{*}{\rotatebox{90}{\textbf{IITD}}}
  & \includegraphics[width=0.10\linewidth]{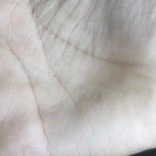}
  & \includegraphics[width=0.10\linewidth]{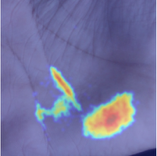}
  & \includegraphics[width=0.10\linewidth]{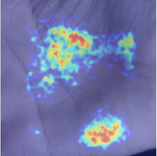}
  & \includegraphics[width=0.10\linewidth]{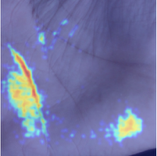}
  & \includegraphics[width=0.10\linewidth]{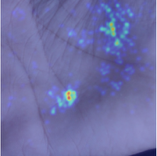}
  & \includegraphics[width=0.10\linewidth]{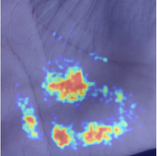}
  & \includegraphics[width=0.10\linewidth]{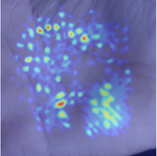} \\

  & \includegraphics[width=0.10\linewidth]{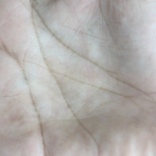}
  & \includegraphics[width=0.10\linewidth]{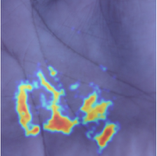}
  & \includegraphics[width=0.10\linewidth]{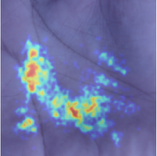}
  & \includegraphics[width=0.10\linewidth]{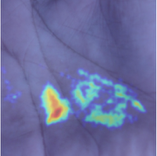}
  & \includegraphics[width=0.10\linewidth]{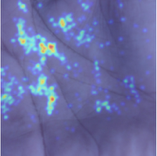}
  & \includegraphics[width=0.10\linewidth]{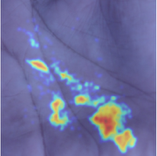}
  & \includegraphics[width=0.10\linewidth]{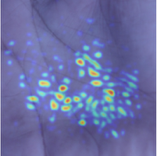} \\[4pt]

\midrule
\multirow{2}{*}{\rotatebox{90}{\textbf{\makecell{Polyu\\IITD}}}}
  & \includegraphics[width=0.10\linewidth]{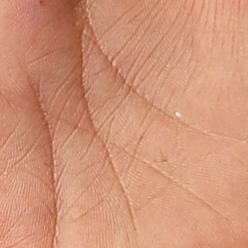}
  & \includegraphics[width=0.10\linewidth]{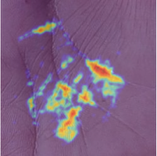}
  & \includegraphics[width=0.10\linewidth]{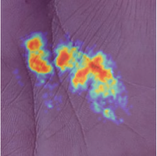}
  & \includegraphics[width=0.10\linewidth]{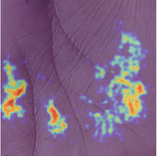}
  & \includegraphics[width=0.10\linewidth]{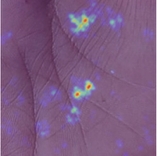}
  & \includegraphics[width=0.10\linewidth]{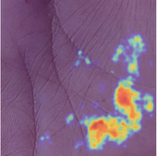}
  & \includegraphics[width=0.10\linewidth]{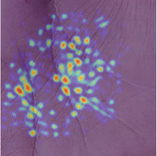} \\

  & \includegraphics[width=0.10\linewidth]{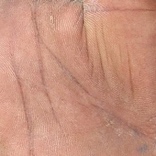}
  & \includegraphics[width=0.10\linewidth]{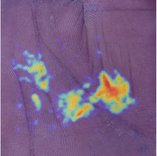}
  & \includegraphics[width=0.10\linewidth]{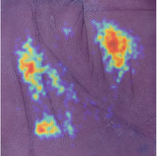}
  & \includegraphics[width=0.10\linewidth]{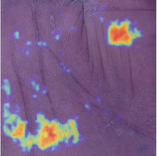}
  & \includegraphics[width=0.10\linewidth]{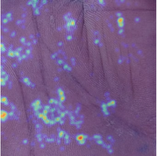}
  & \includegraphics[width=0.10\linewidth]{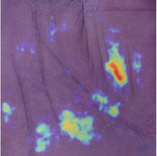}
  & \includegraphics[width=0.10\linewidth]{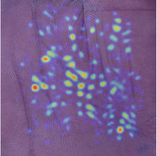} \\[4pt]

\end{tabular}

\caption{Saliency map from the proposed model and baseline models. Each saliency map is overlaid on the respective palmprint image.}
\label{fig:saliency_map}
\end{figure*}
\subsection{Cross-Database Experimental Results} \label{Cross-Database Experimental Results}
This set of experiments evaluates the model's cross-database performance, which more closely simulates real-world applications. The model is pre-trained only on synthesized palm images \cite{genpalmcontactlesspalmprintgenerationdiffusionmodels2024} of left hands, and no further fine-tuning will be performed. In these experiments, only the right-hand images were used under the all-to-all protocols. Two-session protocols were adopted for cross-database evaluations of the MPD, BJTU-PalmV2, and HIT-NIST-V1 datasets, as these datasets contain two sessions of images. These cross-dataset results are shown in Fig. \ref{fig:cross_database_ROC} using comparative ROC plots,  Fig. \ref{fig:cross_database_FPIR_FNIR} using comparative FPIR vs. FNIR plots, and in Fig. \ref{fig:cross_database_CMC} using comparative CMC plots. 

It can be observed from the comparative results in Fig. \ref{fig:cross_database_ROC} and Table \ref{tab:cross_database_ROC} that our model can offer better performance on all the databases considered in this work. The EER values observed from our model are also the lowest, except for the model TIFS 2025 (RegPalm) \cite{regpalmlargescaleopensetpalmprintrecognitionreducing2025} model. For the open-set performance evaluation, the cross-dataset results (widely considered more reliable) in Fig. \ref{fig:cross_database_FPIR_FNIR} indicate that the proposed approach offers the best performance. It can also be observed that, in the comparative CMC plots in Fig. \ref{fig:cross_database_CMC}, our model achieves the best performance across most databases, while TIFS 2025 (RegPalm) yields better results on the IITD and PolyU-IITU databases.

\subsection{Time Complexity Analysis}
This section presents a comprehensive time-complexity analysis of all evaluated models. The GPU-based experiments were conducted on an NVIDIA RTX 4060 GPU, while mobile inference tests were performed on a general-purpose POCO C65 \cite{pococ65specs} mobile device. This analysis evaluated performance using several key metrics, including inference time, number of model parameters, and FLOPs. These results, summarized in Table \ref{tab:Comparative Time Complexity Evaluation}, underscore the merit of the proposed approach for the edge devices.

For completeness, we also evaluated the computational efficiency for the case in which a larger backbone (MobileNetV3 large) is employed. Although this backbone achieved slightly faster inference times, 3.53 $\pm$ 0.51 ms on GPU and 51 ms on mobile, compared to our proposed method. Our method uses FCB and GDConv to improve performance and achieve superior recognition accuracy; the marginal increase in inference time can be an acceptable trade-off. Furthermore, our proposed model substantially reduces the parameter count by 27\%, from 5.48M to 3.95M, compared to the backbone, making it more suitable for resource-constrained environments. Besides, our model requires only 0.07 FLOPs, representing a 77\% reduction compared to RegPalm in TIFS 2025 \cite{regpalmlargescaleopensetpalmprintrecognitionreducing2025}.
\setlength{\fboxrule}{2pt}   
\setlength{\fboxsep}{0pt}   
\begin{figure*}[t]
\centering

\begin{minipage}{0.45\textwidth}
  \centering
  \setlength{\tabcolsep}{2pt}
  \renewcommand{\arraystretch}{1.0}
  \begin{tabular}{c *{4}{c}}
    \rotatebox{90}{\textbf{Subject 341}}
      & \includegraphics[width=0.20\linewidth]{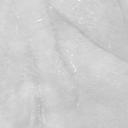}
      & \fcolorbox{red}{white}{\includegraphics[width=0.20\linewidth]{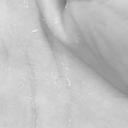}}
      & \includegraphics[width=0.20\linewidth]{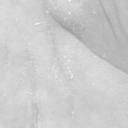}
      & \includegraphics[width=0.20\linewidth]{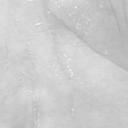} \\[4pt]

    \rotatebox{90}{\textbf{Subject 412}}
      & \includegraphics[width=0.20\linewidth]{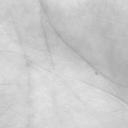}
      & \fcolorbox{red}{white}
      {\includegraphics[width=0.20\linewidth]{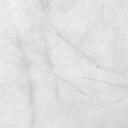}}
      & \includegraphics[width=0.20\linewidth]{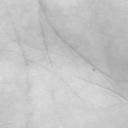}
      & \includegraphics[width=0.20\linewidth]{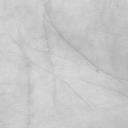} \\[4pt]

    \rotatebox{90}{\textbf{Subject 521}}
      & \includegraphics[width=0.20\linewidth]{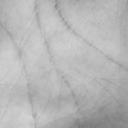}
      & \includegraphics[width=0.20\linewidth]{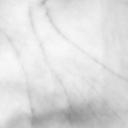}
      & \fcolorbox{red}{white}
      {\includegraphics[width=0.20\linewidth]{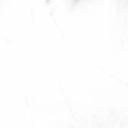}}
      & \fcolorbox{red}{white}
      {\includegraphics[width=0.20\linewidth]{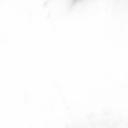}} \\

    \rotatebox{90}{\textbf{}}
      & \emptyimgbox
      & \emptyimgbox
      & \fcolorbox{orange}{white}{\includegraphics[width=0.20\linewidth]{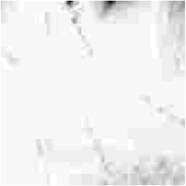}}
      & \fcolorbox{orange}{white}{\includegraphics[width=0.20\linewidth]{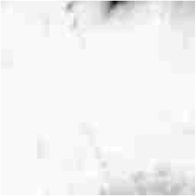}} \\
  \end{tabular}
  \caption{Failure Cases: Samples from subjects 341, 412, 521 in PolyU-IITD database.}
  \label{fig:failure_polyu}
\end{minipage}
\hfill
\begin{minipage}{0.45\textwidth}
  \centering
  \setlength{\tabcolsep}{2pt}
  \renewcommand{\arraystretch}{1.0}
  \begin{tabular}{c *{4}{c}}

    \rotatebox{90}{\textbf{Subject 20}}
      & \fcolorbox{red}{white}
      {\includegraphics[width=0.20\linewidth]{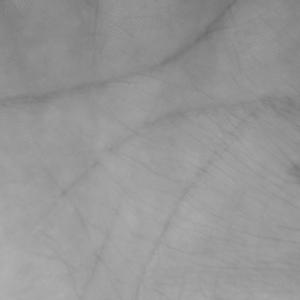}}
      & \includegraphics[width=0.20\linewidth]{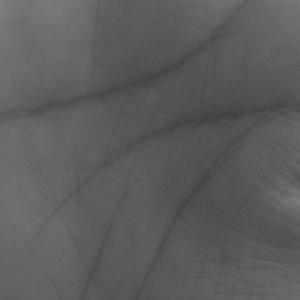}
      & \includegraphics[width=0.20\linewidth]{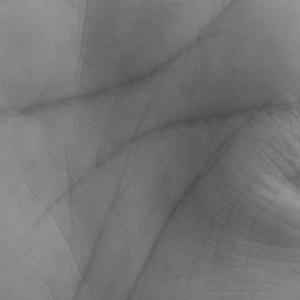}
      & \includegraphics[width=0.20\linewidth]{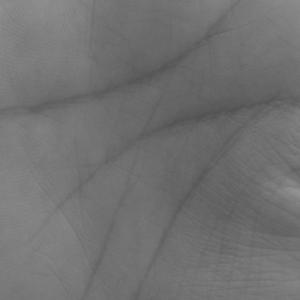} \\[4pt]

    \rotatebox{90}{\textbf{Subject 54}}
      & \fcolorbox{red}{white}
      {\includegraphics[width=0.20\linewidth]{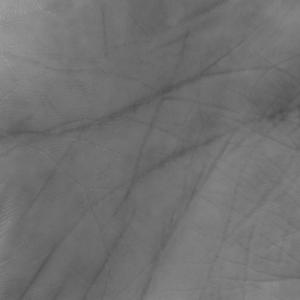}}
      & \includegraphics[width=0.20\linewidth]{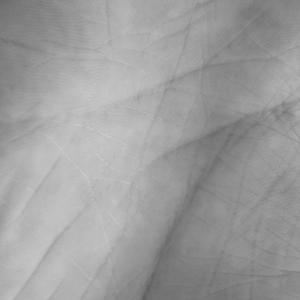}
      & \includegraphics[width=0.20\linewidth]{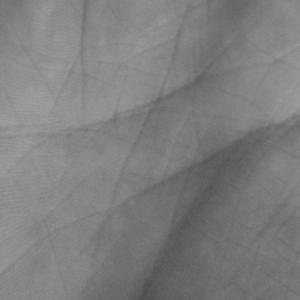}
      & \includegraphics[width=0.20\linewidth]{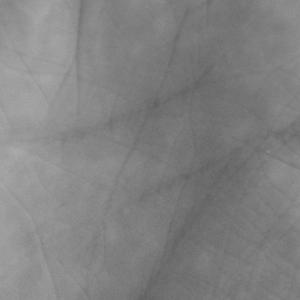} \\[4pt]

    \rotatebox{90}{\textbf{Subject 196}}
      & \fcolorbox{red}{white}
      {\includegraphics[width=0.20\linewidth]{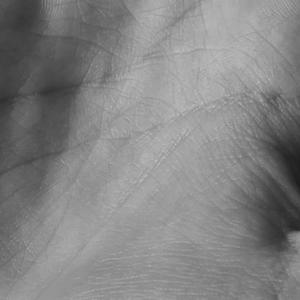}}
      & \fcolorbox{red}{white}
      {\includegraphics[width=0.20\linewidth]{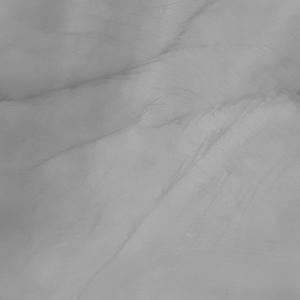}}
      & \includegraphics[width=0.20\linewidth]{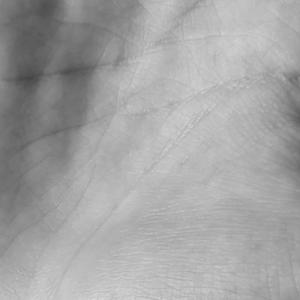}
      & \includegraphics[width=0.20\linewidth]{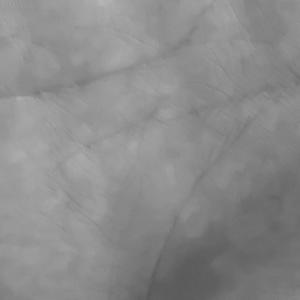} \\[4pt]

    \rotatebox{90}{\textbf{Subject 198}}
      & \fcolorbox{red}{white}
      {\includegraphics[width=0.20\linewidth]{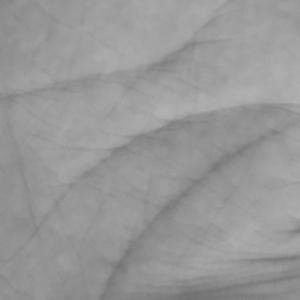}}
      & \fcolorbox{red}{white}
      {\includegraphics[width=0.20\linewidth]{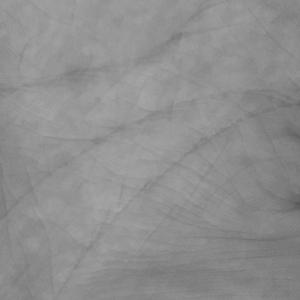}}
      & \includegraphics[width=0.20\linewidth]{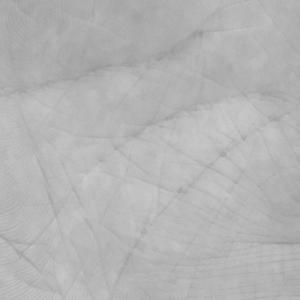}
      & \includegraphics[width=0.20\linewidth]{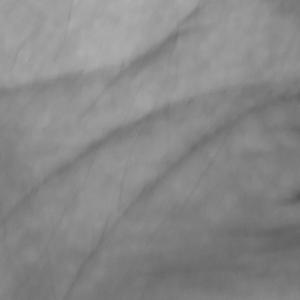} \\

  \end{tabular}
  \caption{Failure Cases: Samples from subjects 20, 54, 196, 198 in MPD MH database.}
  \label{fig:failure_mpd}
\end{minipage}

\end{figure*}


\begin{figure}[t]
\centering
\setlength{\tabcolsep}{2pt}
\renewcommand{\arraystretch}{1.0}

\begin{tabular}{c *{4}{c}}  

  \rotatebox{90}{\textbf{Subject 341}}
  & \multicolumn{4}{c}{
      \includegraphics[width=0.20\linewidth]{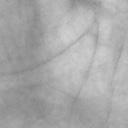}\hspace{2\tabcolsep}
      \includegraphics[width=0.20\linewidth]{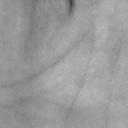}\hspace{2\tabcolsep}
      \fcolorbox{red}{white}
      {\includegraphics[width=0.20\linewidth]{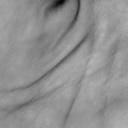}}
  } \\[4pt]

  \rotatebox{90}{\textbf{Subject 412}}
  & \includegraphics[width=0.20\linewidth]{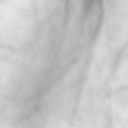}
  & \includegraphics[width=0.20\linewidth]{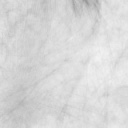}
  & \fcolorbox{red}{white}
      {\includegraphics[width=0.20\linewidth]{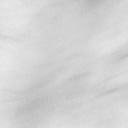}}
  & \fcolorbox{orange}{white}
      {\includegraphics[width=0.20\linewidth]{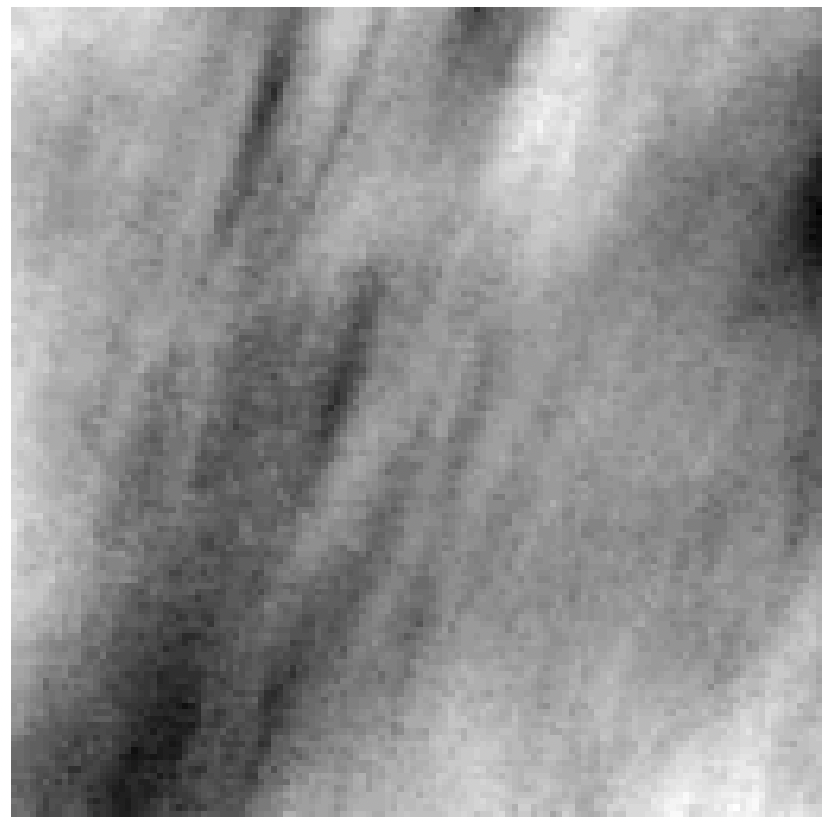}} \\[4pt]

  \rotatebox{90}{\textbf{Subject 521}}
  & \multicolumn{4}{c}{
      \fcolorbox{red}{white}
      {\includegraphics[width=0.20\linewidth]{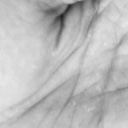}}\hspace{2\tabcolsep}
      \includegraphics[width=0.20\linewidth]{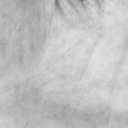}\hspace{2\tabcolsep}
      \includegraphics[width=0.20\linewidth]{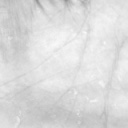}
  } \\

\end{tabular}

\caption{Failure Cases: Samples from subjects 84, 528, 1024 in K11-Hand database.}
\label{fig:failure_k11}
\end{figure}

\begin{figure}[t]
\begin{minipage}[t]{0.48\textwidth}
\centering
  \centering
  \includegraphics[width=\linewidth]{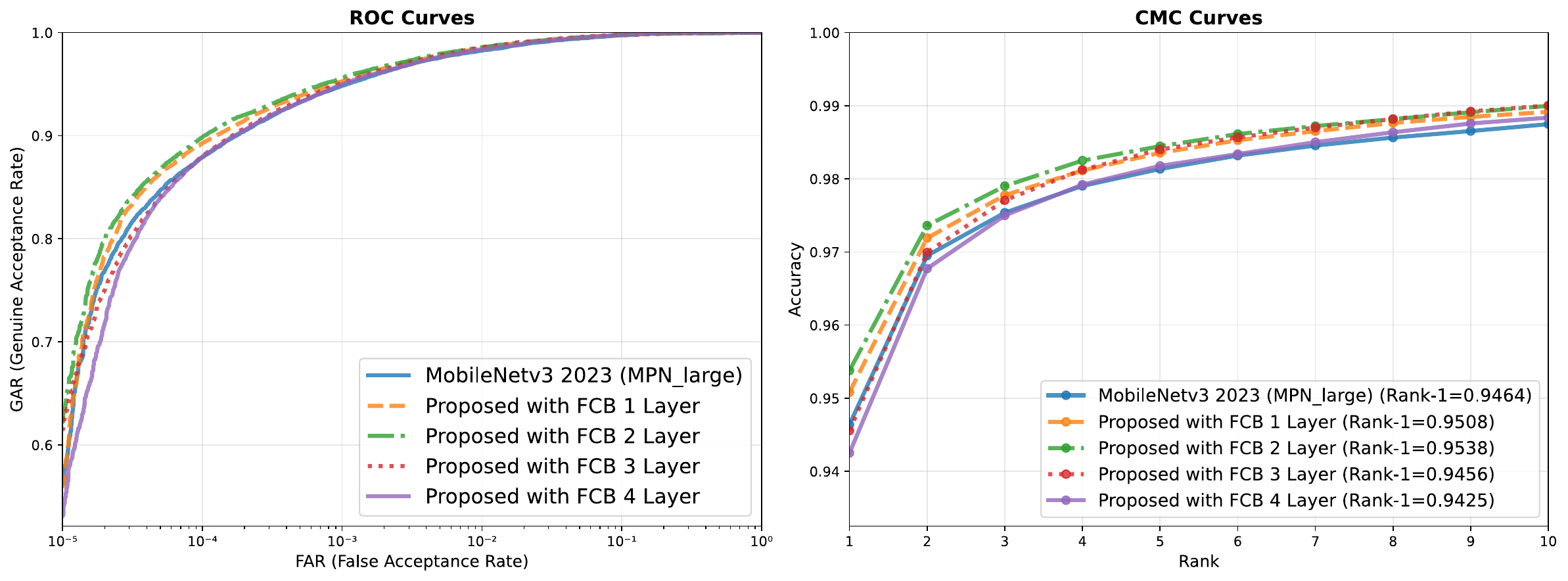}
  \caption{Ablation Study of FCB Layer Number}
  \label{fig:fcb_ablation_curve}
  \end{minipage}

\begin{minipage}[t]{0.48\textwidth}
\vspace{15pt}
  \centering
\refstepcounter{table}
  \label{tab:fcb_ablation}      
  \small \MakeUppercase{Table \thetable}: Summary of Fig. \ref{fig:fcb_ablation_curve} different FCB layer results
  \vspace{0.5em}

  \scriptsize
  \setlength{\tabcolsep}{5pt}
  \begin{tabular}{l ccccc}
    \toprule
    \multirow{2}{*}{Algorithm}
      & \multirow{2}{*}{\makecell{Rank-one\\Accuracy}}
      & \multirow{2}{*}{EER}
      & \multicolumn{3}{c}{GAR@FAR} \\
    \cmidrule(lr){4-6}
      & & & $10^{-3}$ & $10^{-4}$ & $10^{-5}$ \\
    \midrule
    MobileNetV3(MPN\_large)       & 94.64\% & 1.45\% & 94.84\% & 87.91\% & 56.23\% \\
    Proposed FCB 1 layer          & 95.08\% & 1.29\% & 95.29\% & 89.26\% & 55.78\% \\
    \textbf{Proposed FCB 2 layer} & \textbf{95.38\%} & \textbf{1.25\%} & \textbf{95.61\%} & \textbf{89.85\%} & \textbf{62.20\%} \\
    Proposed FCB 3 layer          & 94.56\% & 1.26\% & 95.13\% & 88.01\% & 61.36\% \\
    Proposed FCB 4 layer          & 94.25\% & 1.35\% & 95.00\% & 87.97\% & 52.80\% \\
    \bottomrule
  \end{tabular}
  \end{minipage}
\end{figure}

\begin{figure*}[t]
\begin{minipage}{\textwidth}
\centering

\begin{minipage}[c]{0.32\textwidth}
  \centering
  \includegraphics[width=\linewidth]{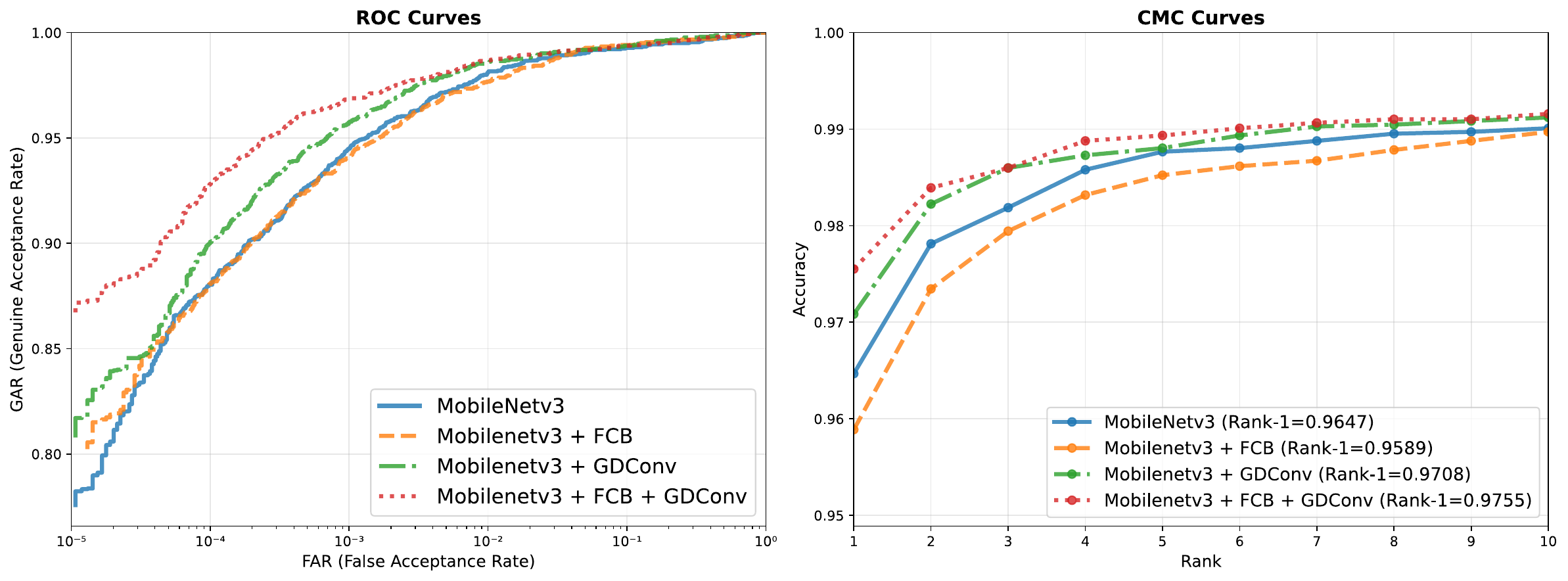}
  \small{(a) IITD}
\end{minipage}%
\hfill%
\begin{minipage}[c]{0.32\textwidth}
  \centering
  \includegraphics[width=\linewidth]{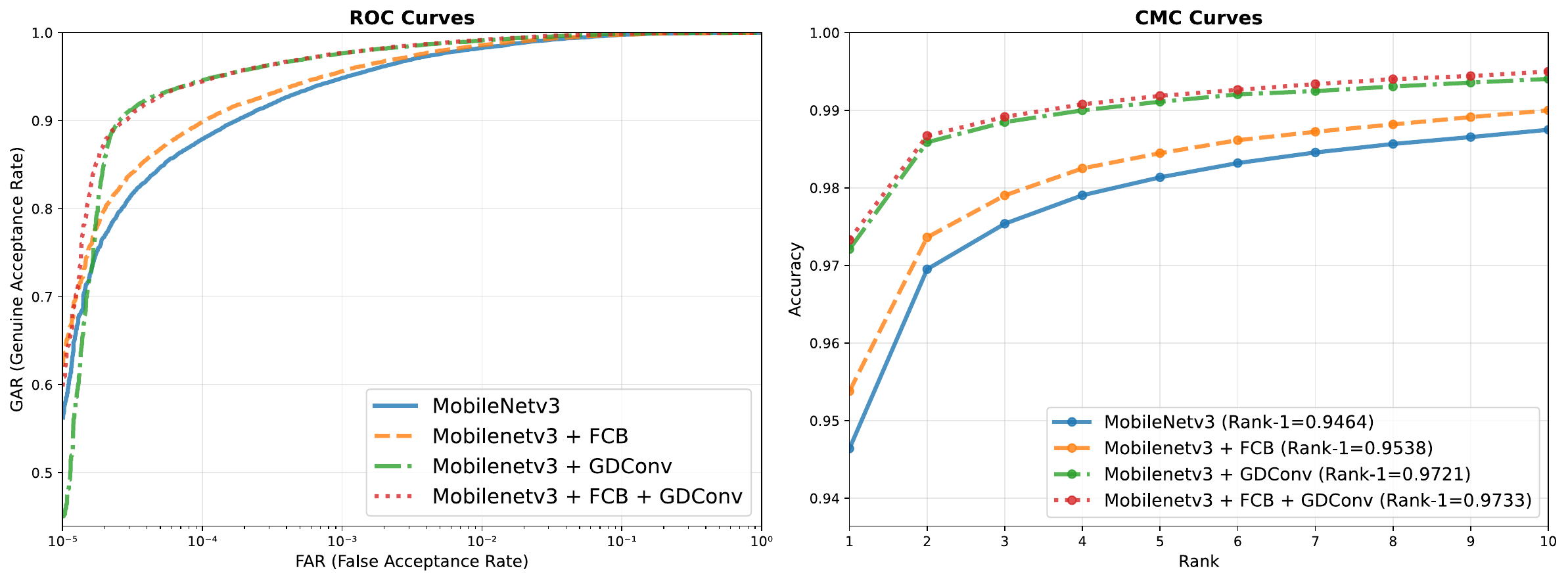}
  \small{(b) PolyU-IITD}
\end{minipage}%
\hfill%
\begin{minipage}[c]{0.32\textwidth}
  \centering
  \includegraphics[width=\linewidth]{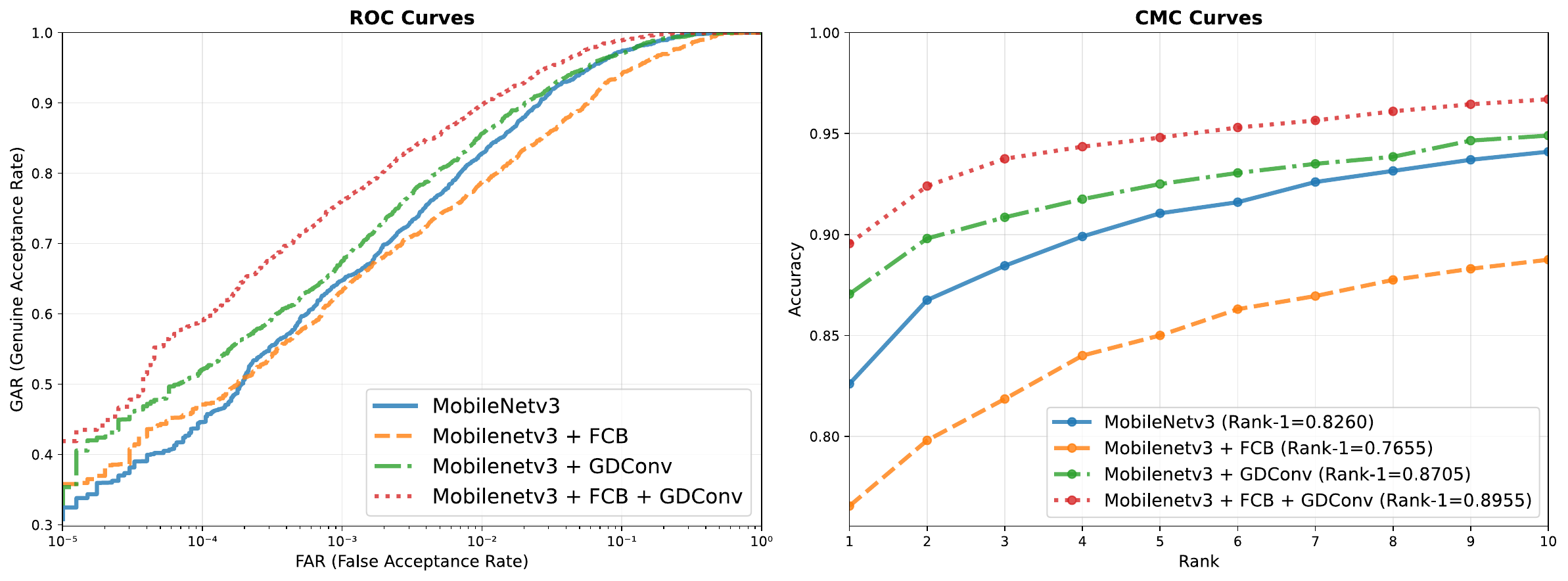}
  \small{(c) MPD-MH}
\end{minipage}

\caption{Ablation Analysis of Each Component Evaluated on IITD, PolyU-IITD and MPD-MH Databases}
\label{fig:ablation_component}
\end{minipage}

\vspace{1.5em}

\begin{minipage}{\textwidth}
\centering
\refstepcounter{table}
  \small \MakeUppercase{Table \thetable}: Summary of Fig. \ref{fig:ablation_component} each component results
  \vspace{0.5em}
\label{tab:ablation_component}
\footnotesize
\setlength{\tabcolsep}{5pt}
\begin{tabular}{l l ccccc}
\toprule
\multirow{2}{*}{Dataset}
  & \multirow{2}{*}{Model}
  & \multirow{2}{*}{\makecell{Rank-one\\Accuracy}}
  & \multirow{2}{*}{EER}
  & \multicolumn{3}{c}{GAR@FAR} \\
\cmidrule(lr){5-7}
  & & & & $10^{-3}$ & $10^{-4}$ & $10^{-5}$ \\
\midrule
\multirow{4}{*}{IITD\cite{iitdelhitouchlesspalmprintdatabaseversion}}
  & MobileNetV3                        & 96.47\% & 1.57\% & 94.49\% & 87.97\% & 77.38\% \\
  & MobileNetV3 + FCB                  & 95.89\% & 1.70\% & 94.03\% & 88.07\% & 79.41\% \\
  & MobileNetV3 + GDConv               & 97.08\% & 1.33\% & 95.70\% & 90.00\% & 79.67\% \\
  & \textbf{MobileNetV3 + FCB + GDConv}& \textbf{97.55\%} & \textbf{1.26\%} & \textbf{96.85\%} & \textbf{92.79\%} & \textbf{86.30\%} \\
\midrule
\multirow{4}{*}{PolyU-IITD\cite{polyuiitdcontactlesspalmprintimagesdatabaseversion}}
  & MobileNetV3                        & 94.64\% & 1.45\% & 94.84\% & 87.91\% & 56.23\% \\
  & MobileNetV3 + FCB                  & 95.38\% & 1.25\% & 95.61\% & 89.86\% & \textbf{62.20\%} \\
  & MobileNetV3 + GDConv               & 97.21\% & 0.91\% & 97.65\% & \textbf{94.57\%} & 44.88\% \\
  & \textbf{MobileNetV3 + FCB + GDConv}& \textbf{97.33\%} & \textbf{0.89\%} & \textbf{97.69\%} & 94.44\% & 59.78\% \\
\midrule
\multirow{4}{*}{MPD MH\cite{palmprintverificationsmartphonesdatabase}}
  & MobileNetV3                        & 82.60\% & 5.45\% & 64.75\% & 44.60\% & 30.80\% \\
  & MobileNetV3 + FCB                  & 76.55\% & 7.40\% & 63.15\% & 47.00\% & 35.65\% \\
  & MobileNetV3 + GDConv               & 87.05\% & 5.27\% & 67.45\% & 52.05\% & 32.75\% \\
  & \textbf{MobileNetV3 + FCB + GDConv}& \textbf{89.55\%} & \textbf{3.98\%} & \textbf{76.10\%} & \textbf{59.10\%} & \textbf{41.70\%} \\
\bottomrule
\end{tabular}
\end{minipage}
\end{figure*}

\section{DISCUSSION\label{discussion}}
This section features a comparative evaluation of saliency map visualizations, an ablation study to validate our architectural choices, and a detailed analysis of failure cases.

\subsection{Visualization Analysis}%
To visualize our model's feature extraction capabilities, we generated localized saliency maps using samples from the cross-database evaluation (Sec. \ref{Cross-Database Experimental Results}). As illustrated in Figure \ref{fig:saliency_map}, the proposed method accurately assigns higher importance to regions containing principal lines and unique morphological patterns. While the baseline methods \cite{mobilecontactlesspalmprintrecognitionusemultiscale2024, regpalmlargescaleopensetpalmprintrecognitionreducing2025, sf2netsequencefeaturefusionnetworkpalmprint2025} also attend to the principal line regions, their attention weights are noticeably diffused, limiting their ability to resolve fine-grained spatial details. In contrast, our method can achieve a more precise, concentrated weight distribution that closely mirrors the ViT method (Palm-id) \cite{mobilecontactlesspalmprintrecognitionusemultiscale2024}, ensuring that attention remains strictly focused on key discriminative regions.

\subsection{Failure Case Analysis}
This section analyzes the failed match cases across the PolyU-IITD, MPD, and K11-Hand datasets, illustrated in Fig. \ref{fig:failure_polyu}, Fig. \ref{fig:failure_mpd} and Fig. \ref{fig:failure_k11}. In these figures, images that (incorrectly) generate low match scores are highlighted with red boxes and displayed alongside a clear sample from the same subject for comparison. Our analysis reveals that these mismatches are primarily due to significant variations in illumination, contrast, and palmprint deformation. For instance, because the MPD dataset was acquired across multiple sessions, it exhibits significant illumination changes that can limit accurate matching. In the PolyU-IITD dataset, failures frequently occur from severe overexposure to direct sunlight; notably, Subject 521 includes two such degraded, overexposed images. Although preprocessing normalization partially recovers the palmprint region in these images, critical features such as the (middle) principal line remain obscured (indicated by orange boxes). Similarly, in the K11-Hand dataset, the image for Subject 528 is heavily blurred, and normalization fails to recover any usable palmprint texture (as indicated by the orange boxes). Overall, these failure cases indicate that the model's matching performance remains highly vulnerable to extreme illumination changes and image degradation.

\subsection{Ablation Analysis}
\label{Ablation Analysis}
In this section, we evaluate the contribution of each individual component to the model's performance. 

\begin{enumerate}[itemsep=10pt] 
    \item Comparison of the Number of FCB Layers

    To determine the optimal network configuration, we investigated the performance impact of integrating FCB layers into the MobileNetV3-Large framework. We replaced the final 1 to 4 inverted residual blocks with FCB layers and evaluated them on the PolyU-IITD database using the all-to-all protocol. As summarized in Table \ref{tab:fcb_ablation} and Fig. \ref{fig:fcb_ablation_curve}, the model achieves its highest performance improvement when exactly two inverted residual blocks are replaced. Based on these observations, this two-layer replacement strategy is utilized for all remaining performance evaluations in our ablation study.
    
    \item Analysis of Component Contributions
    
    To evaluate the individual contributions of the key components within our framework, we conducted a detailed ablation study. We compared the baseline MobileNetV3 against three variants: MobileNetV3 integrated with two FCB layers, MobileNetV3 with GDConv, and the proposed model combining both FCB and GDConv. Our evaluations in Fig. \ref{fig:ablation_component} across the IITD, PolyU-IITD, and MPD-MH contactless palmprint databases indicate that each module, when used independently, improves the baseline accuracy. Furthermore, combining both the FCB and GDConv modules offers the highest overall model performance.
\end{enumerate}

\section{Conclusions and Further Work \label{conclusion}}

This paper presents a lightweight, spectral-domain framework for accurately matching contactless palmprints on edge devices. Our hybrid design leverages a Fourier Convolution Block (FCB) combined with a lightweight backbone to capture global dependencies. This approach can address a core limitation of CNNs without incurring the high computational costs of popular  Vision Transformers. Extensive evaluations across multiple datasets, including cross-dataset and challenging match protocols (Sec. \ref{experiment_result}), confirm that our method can offer highly competitive results against recent benchmarks. Consequently, this approach is highly optimized for deployment on resource-constrained mobile hardware requiring low latency and minimal memory.

While our framework achieves highly competitive results, several important avenues for future research remain. Like many contemporary deep learning models, our current framework lacks interpretability and relies heavily on pre-defined palmprint regions. Future work should therefore aim to improve model transparency and explore an end-to-end framework. Synthesizing palmprint data with complex, real-world covariates (e.g., extreme variations in pose and imaging distance) is another direction for further work. Effectively utilizing such synthetic datasets during model training will be crucial for enhancing real-world robustness and generalization.

\bibliographystyle{IEEEtran}
\bibliography{reference}

@misc{11khandsdataset,
  title = {11k {{Hands}} Dataset},
  author = {Afifi, Mahmoud},
  howpublished = {\url{https://sites.google.com/view/11khands}}
}

@misc{11khandsgenderrecognitionbiometricidentification2018,
  title = {{{11K Hands}}: {{Gender}} Recognition and Biometric Identification Using a Large Dataset of Hand Images},
  author = {Afifi, Mahmoud},
  year = 2018,
  month = sep,
  number = {arXiv:1711.04322},
  eprint = {1711.04322},
  primaryclass = {cs},
  publisher = {arXiv},
  doi = {10.48550/arXiv.1711.04322},
  archiveprefix = {arXiv},
  howpublished = {arXiv preprint arXiv:1711.04322}
}

@article{3dfeaturedescriptorrecoveredsingle2d2016,
  title = {A {{3D Feature Descriptor Recovered}} from a {{Single 2D Palmprint Image}}},
  author = {Zheng, Qian and Kumar, Ajay and Pan, Gang},
  year = 2016,
  month = jun,
  journal = {IEEE Transactions on Pattern Analysis and Machine Intelligence},
  volume = {38},
  number = {6},
  pages = {1272--1279},
  issn = {0162-8828, 2160-9292},
  doi = {10.1109/TPAMI.2015.2509968}
}

@incollection{bezierpalmfreelunchpalmprintrecognition2022,
  title = {{{B\'ezierPalm}}: {{A Free Lunch}} for {{Palmprint Recognition}}},
  booktitle = {Computer {{Vision}} -- {{ECCV}} 2022},
  author = {Zhao, Kai and Shen, Lei and Zhang, Yingyi and Zhou, Chuhan and Wang, Tao and Zhang, Ruixin and Ding, Shouhong and Jia, Wei and Shen, Wei},
  editor = {Avidan, Shai and Brostow, Gabriel and Ciss{\'e}, Moustapha and Farinella, Giovanni Maria and Hassner, Tal},
  year = 2022,
  volume = {13673},
  pages = {19--36},
  publisher = {Springer Nature Switzerland},
  address = {Cham},
  doi = {10.1007/978-3-031-19778-9_2},
  isbn = {978-3-031-19777-2 978-3-031-19778-9}
}

@misc{bjtu_palmv2roihitnistroi,
  title = {{{BJTU}}\_{{PalmV2 ROI}}, {{HIT-NIST ROI}}},
  howpublished = {\url{https://github.com/godfatherwang2/RDRLA}}
}

@article{boostingpalmprintidentificationgenderinformationusing2019,
  title = {Boosting Palmprint Identification with Gender Information Using {{DeepNet}}},
  author = {Chai, Tingting and Prasad, Shitala and Wang, Shenghui},
  year = 2019,
  month = oct,
  journal = {Future Generation Computer Systems},
  volume = {99},
  pages = {41--53},
  issn = {0167739X},
  doi = {10.1016/j.future.2019.04.013}
}

@misc{casiapalmprintimagedatabase,
  title = {{{CASIA Palmprint Image Database}}},
  author = {{BIT}},
  howpublished = {\url{http://biometrics.idealtest.org/dbDetailForUser.do?id=5#/datasetDetail/5}}
}

@misc{coeppalmprintdatabase,
  title = {{{COEP Palm Print Database}}},
  author = {{COEP Technological University}},
  howpublished = {\url{https://www.coep.org.in/resources/coeppalmprintdatabase}}
}

@article{contactlessbiometricidentificationusing3dfinger2020,
  title = {Contactless {{Biometric Identification Using 3D Finger Knuckle Patterns}}},
  author = {Cheng, Kevin H. M. and Kumar, Ajay},
  year = 2020,
  month = aug,
  journal = {IEEE Transactions on Pattern Analysis and Machine Intelligence},
  volume = {42},
  number = {8},
  pages = {1868--1883},
  issn = {0162-8828, 2160-9292, 1939-3539},
  doi = {10.1109/TPAMI.2019.2904232}
}

@inproceedings{contactlesspalmprintrecognitionchildren2023,
  title = {Contactless {{Palmprint Recognition}} for {{Children}}},
  booktitle = {2023 {{International Conference}} of the {{Biometrics Special Interest Group}} ({{BIOSIG}})},
  author = {Godbole, Akash and Grosz, Steven A. and Jain, Anil K.},
  year = 2023,
  month = sep,
  pages = {1--7},
  publisher = {IEEE},
  address = {Darmstadt, Germany},
  doi = {10.1109/BIOSIG58226.2023.10345994},
  isbn = {979-8-3503-3655-9}
}

@inproceedings{cosfacelargemargincosinelossdeep2018,
  title = {{{CosFace}}: {{Large Margin Cosine Loss}} for {{Deep Face Recognition}}},
  booktitle = {2018 {{IEEE}}/{{CVF Conference}} on {{Computer Vision}} and {{Pattern Recognition}}},
  author = {Wang, Hao and Wang, Yitong and Zhou, Zheng and Ji, Xing and Gong, Dihong and Zhou, Jingchao and Li, Zhifeng and Liu, Wei},
  year = 2018,
  month = jun,
  pages = {5265--5274},
  publisher = {IEEE},
  address = {Salt Lake City, UT},
  doi = {10.1109/CVPR.2018.00552},
  isbn = {978-1-5386-6420-9}
}

@inproceedings{deepresiduallearningimagerecognition2016,
  title = {Deep {{Residual Learning}} for {{Image Recognition}}},
  booktitle = {2016 {{IEEE Conference}} on {{Computer Vision}} and {{Pattern Recognition}} ({{CVPR}})},
  author = {He, Kaiming and Zhang, Xiangyu and Ren, Shaoqing and Sun, Jian},
  year = 2016,
  month = jun,
  pages = {770--778},
  publisher = {IEEE},
  address = {Las Vegas, NV, USA},
  doi = {10.1109/CVPR.2016.90},
  isbn = {978-1-4673-8851-1}
}

@inproceedings{diffpalmrealisticpalmprintgenerationpolynomialcreases2025,
  title = {Diff-{{Palm}}: {{Realistic Palmprint Generation}} with {{Polynomial Creases}} and {{Intra-Class Variation Controllable Diffusion Models}}},
  booktitle = {2025 {{IEEE}}/{{CVF Conference}} on {{Computer Vision}} and {{Pattern Recognition}} ({{CVPR}})},
  author = {Jin, Jianlong and Zhao, Chenglong and Zhang, Ruixin and Shang, Sheng and Xu, Jianqing and Zhang, Jingyun and Wang, ShaoMing and Zhao, Yang and Ding, Shouhong and Jia, Wei and Wu, Yunsheng},
  year = 2025,
  month = jun,
  pages = {26367--26376},
  publisher = {IEEE},
  address = {Nashville, TN, USA},
  doi = {10.1109/CVPR52734.2025.02455},
  isbn = {979-8-3315-4364-8}
}

@article{discriminativemultiviewlearningrobustpalmprintfeature2024,
  title = {Discriminative {{Multiview Learning}} for {{Robust Palmprint Feature Representation}} and {{Recognition}}},
  author = {Li, Shuyi and Zhou, Jianhang and Zhang, Bob and Wu, Lifang and Jian, Meng},
  year = 2024,
  month = jul,
  journal = {IEEE Transactions on Biometrics, Behavior, and Identity Science},
  volume = {6},
  number = {3},
  pages = {304--313},
  issn = {2637-6407},
  doi = {10.1109/TBIOM.2024.3401574}
}

@inproceedings{explainableunprecedentedaccuracymatchingchallengingfinger2025,
  title = {Towards {{Explainable}} and {{Unprecedented Accuracy}} in {{Matching Challenging Finger Crease Patterns}}},
  booktitle = {2025 {{IEEE}}/{{CVF Conference}} on {{Computer Vision}} and {{Pattern Recognition}} ({{CVPR}})},
  author = {Zhou, Zhenyu and Dong, Chengdong and Kumar, Ajay},
  year = 2025,
  month = jun,
  pages = {6212--6221},
  publisher = {IEEE},
  address = {Nashville, TN, USA},
  doi = {10.1109/CVPR52734.2025.00582},
  isbn = {979-8-3315-4364-8}
}

@article{fourierconvolutionblockglobalreceptivefield2025,
  title = {Fourier {{Convolution Block}} with Global Receptive Field for {{MRI}} Reconstruction},
  author = {Sun, Haozhong and Li, Yuze and Li, Zhongsen and Yang, Runyu and Xu, Ziming and Dou, Jiaqi and Qi, Haikun and Chen, Huijun},
  year = 2025,
  month = jan,
  journal = {Medical Image Analysis},
  volume = {99},
  pages = {103349},
  issn = {13618415},
  doi = {10.1016/j.media.2024.103349}
}

@inproceedings{genpalmcontactlesspalmprintgenerationdiffusionmodels2024,
  title = {{{GenPalm}}: {{Contactless Palmprint Generation}} with {{Diffusion Models}}},
  booktitle = {2024 {{IEEE International Joint Conference}} on {{Biometrics}} ({{IJCB}})},
  author = {Grosz, Steven A. and Jain, Anil K.},
  year = 2024,
  month = sep,
  pages = {1--9},
  publisher = {IEEE},
  address = {Buffalo, NY, USA},
  doi = {10.1109/IJCB62174.2024.10744493},
  isbn = {979-8-3503-6413-2}
}

@misc{iitdelhitouchlesspalmprintdatabaseversion,
  title = {{{IIT Delhi Touchless Palmprint Database}} ({{Version}} 1.0)},
  howpublished = {\url{https://www4.comp.polyu.edu.hk/~csajaykr/IITD/Database_Palm.htm}}
}

@article{imagenetlargescalevisualrecognitionchallenge2015,
  title = {{{ImageNet Large Scale Visual Recognition Challenge}}},
  author = {Russakovsky, Olga and Deng, Jia and Su, Hao and Krause, Jonathan and Satheesh, Sanjeev and Ma, Sean and Huang, Zhiheng and Karpathy, Andrej and Khosla, Aditya and Bernstein, Michael and Berg, Alexander C. and {Fei-Fei}, Li},
  year = 2015,
  month = dec,
  journal = {International Journal of Computer Vision},
  volume = {115},
  number = {3},
  pages = {211--252},
  issn = {0920-5691, 1573-1405},
  doi = {10.1007/s11263-015-0816-y}
}

@misc{imageworth16x16wordstransformersimage2021,
  title = {An {{Image}} Is {{Worth}} 16x16 {{Words}}: {{Transformers}} for {{Image Recognition}} at {{Scale}}},
  author = {Dosovitskiy, Alexey and Beyer, Lucas and Kolesnikov, Alexander and Weissenborn, Dirk and Zhai, Xiaohua and Unterthiner, Thomas and Dehghani, Mostafa and Minderer, Matthias and Heigold, Georg and Gelly, Sylvain and Uszkoreit, Jakob and Houlsby, Neil},
  year = 2021,
  month = jun,
  number = {arXiv:2010.11929},
  eprint = {2010.11929},
  primaryclass = {cs},
  publisher = {arXiv},
  doi = {10.48550/arXiv.2010.11929},
  archiveprefix = {arXiv},
  howpublished = {arXiv preprint arXiv:2010.11929}
}

@article{jointfingervalleypointsfreeroidetection2025,
  title = {Joint {{Finger Valley Points-Free ROI Detection}} and {{Recurrent Layer Aggregation}} for {{Palmprint Recognition}} in {{Open Environment}}},
  author = {Chai, Tingting and Wang, Xin and Li, Ru and Jia, Wei and Wu, Xiangqian},
  year = 2025,
  journal = {IEEE Transactions on Information Forensics and Security},
  volume = {20},
  pages = {421--435},
  issn = {1556-6013, 1556-6021},
  doi = {10.1109/TIFS.2024.3516539}
}

@article{learningfrequencyawarecommonfeaturevisnirheterogeneous2024,
  title = {Learning {{Frequency-Aware Common Feature}} for {{VIS-NIR Heterogeneous Palmprint Recognition}}},
  author = {Fei, Lunke and Su, Le and Zhang, Bob and Zhao, Shuping and Wen, Jie and Li, Xiaoping},
  year = 2024,
  journal = {IEEE Transactions on Information Forensics and Security},
  volume = {19},
  pages = {7604--7618},
  issn = {1556-6013, 1556-6021},
  doi = {10.1109/TIFS.2024.3441945}
}

@article{mobilecontactlesspalmprintrecognitionusemultiscale2024,
  title = {Mobile {{Contactless Palmprint Recognition}}: {{Use}} of {{Multiscale}}, {{Multimodel Embeddings}}},
  author = {Grosz, Steven A. and Godbole, Akash and Jain, Anil K.},
  year = 2024,
  journal = {IEEE Transactions on Information Forensics and Security},
  volume = {19},
  pages = {8428--8440},
  issn = {1556-6013, 1556-6021},
  doi = {10.1109/TIFS.2024.3413631}
}

@misc{mobilenetsefficientconvolutionalneuralnetworksmobile2017,
  title = {{{MobileNets}}: {{Efficient Convolutional Neural Networks}} for {{Mobile Vision Applications}}},
  author = {Howard, Andrew G. and Zhu, Menglong and Chen, Bo and Kalenichenko, Dmitry and Wang, Weijun and Weyand, Tobias and Andreetto, Marco and Adam, Hartwig},
  year = 2017,
  month = apr,
  number = {arXiv:1704.04861},
  eprint = {1704.04861},
  primaryclass = {cs},
  publisher = {arXiv},
  doi = {10.48550/arXiv.1704.04861},
  archiveprefix = {arXiv},
  howpublished = {arXiv preprint arXiv:1704.04861}
}

@article{moreaccuratematchingcontactlesspalmprintimages2019,
  title = {Toward {{More Accurate Matching}} of {{Contactless Palmprint Images Under Less Constrained Environments}}},
  author = {Kumar, Ajay},
  year = 2019,
  month = jan,
  journal = {IEEE Transactions on Information Forensics and Security},
  volume = {14},
  number = {1},
  pages = {34--47},
  issn = {1556-6013, 1556-6021},
  doi = {10.1109/TIFS.2018.2837669}
}

@misc{palmprintverificationsmartphones2020,
  title = {Towards {{Palmprint Verification On Smartphones}}},
  author = {Zhang, Yingyi and Zhang, Lin and Zhang, Ruixin and Li, Shaoxin and Li, Jilin and Huang, Feiyue},
  year = 2020,
  month = aug,
  number = {arXiv:2003.13266},
  eprint = {2003.13266},
  primaryclass = {cs},
  publisher = {arXiv},
  doi = {10.48550/arXiv.2003.13266},
  archiveprefix = {arXiv},
  howpublished = {arXiv preprint arXiv:2003.13266}
}

@misc{palmprintverificationsmartphonesdatabase,
  title = {Towards {{Palmprint Verification On Smartphones Database}}},
  author = {{Yingyi Zhang, Lin Zhang, Ruixin Zhang, Shaoxin Li, Jilin Li, and Feiyue Huang}},
  howpublished = {\url{https://cslinzhang.github.io/MobilePalmPrint/}}
}

@article{pfigpalmcontrollablepalmprintgenerationpixelfeature2025,
  title = {{{PFIG-Palm}}: {{Controllable Palmprint Generation}} via {{Pixel}} and {{Feature Identity Guidance}}},
  author = {Zou, Yuchen and Shao, Huikai and Liu, Chengcheng and Zhu, Siyu and Hou, Zongqing and Zhong, Dexing},
  year = 2025,
  journal = {IEEE Transactions on Image Processing},
  volume = {34},
  pages = {6603--6615},
  issn = {1057-7149, 1941-0042},
  doi = {10.1109/TIP.2025.3616611}
}

@article{phasebasedpalmprintidentificationconvolutionalsparsecoding2022,
  title = {Phase-{{Based Palmprint Identification With Convolutional Sparse Coding}}},
  author = {{Marval-Perez}, Luis Rafael and Ito, Koichi and Aoki, Takafumi},
  year = 2022,
  month = jul,
  journal = {IEEE Transactions on Biometrics, Behavior, and Identity Science},
  volume = {4},
  number = {3},
  pages = {424--438},
  issn = {2637-6407},
  doi = {10.1109/TBIOM.2022.3183568}
}

@misc{polyuiitdcontactlesspalmprintimagesdatabaseversion,
  title = {{{PolyU-IITD Contactless Palmprint Images Database}} ({{Version}} 3.0)},
  howpublished = {\url{https://www4.comp.polyu.edu.hk/~csajaykr/palmprint3.htm}}
}

@article{regpalmlargescaleopensetpalmprintrecognitionreducing2025,
  title = {{{RegPalm}}: {{Toward Large-Scale Open-Set Palmprint Recognition}} by {{Reducing Pattern Variance}}},
  author = {Zhong, Yaoyao and Chai, Weilong and Wang, Libin and Zheng, Dandan and Fu, Huiyuan and Ma, Huadong},
  year = 2025,
  journal = {IEEE Transactions on Information Forensics and Security},
  volume = {20},
  pages = {8541--8554},
  issn = {1556-6013, 1556-6021},
  doi = {10.1109/TIFS.2025.3593352}
}

@inproceedings{rpgpalmrealisticpseudodatagenerationpalmprintrecognition2023,
  title = {{{RPG-Palm}}: {{Realistic Pseudo-data Generation}} for {{Palmprint Recognition}}},
  booktitle = {2023 {{IEEE}}/{{CVF International Conference}} on {{Computer Vision}} ({{ICCV}})},
  author = {Shen, Lei and Jin, Jianlong and Zhang, Ruixin and Li, Huaen and Zhao, Kai and Zhang, Yingyi and Zhang, Jingyun and Ding, Shouhong and Zhao, Yang and Jia, Wei},
  year = 2023,
  month = oct,
  pages = {19548--19559},
  publisher = {IEEE},
  address = {Paris, France},
  doi = {10.1109/ICCV51070.2023.01796},
  isbn = {979-8-3503-0718-4}
}

@inproceedings{searchingmobilenetv32019,
  title = {Searching for {{MobileNetV3}}},
  booktitle = {2019 {{IEEE}}/{{CVF International Conference}} on {{Computer Vision}} ({{ICCV}})},
  author = {Howard, Andrew and Sandler, Mark and Chen, Bo and Wang, Weijun and Chen, Liang-Chieh and Tan, Mingxing and Chu, Grace and Vasudevan, Vijay and Zhu, Yukun and Pang, Ruoming and Adam, Hartwig and Le, Quoc},
  year = 2019,
  month = oct,
  pages = {1314--1324},
  publisher = {IEEE},
  address = {Seoul, Korea (South)},
  doi = {10.1109/ICCV.2019.00140},
  isbn = {978-1-7281-4803-8}
}

@article{sf2netsequencefeaturefusionnetworkpalmprint2025,
  title = {{{SF2Net}}: {{Sequence Feature Fusion Network}} for {{Palmprint Verification}}},
  author = {Liu, Yunlong and Leng, Lu and Yang, Ziyuan and Beng Jin Teoh, Andrew and Zhang, Bob},
  year = 2025,
  journal = {IEEE Transactions on Information Forensics and Security},
  volume = {20},
  pages = {9936--9949},
  issn = {1556-6013, 1556-6021},
  doi = {10.1109/TIFS.2025.3611692}
}

@misc{tongjicontactlesspalmprintdataset,
  title = {Tongji {{Contactless Palmprint Dataset}}},
  author = {{Lin Zhang, Lida Li, Anqi Yang, Ying Shen, and Meng Yang}},
  howpublished = {\url{https://cslinzhang.github.io/ContactlessPalm/}}
}

@article{videobasedmobilepalmprintdatasetilluminationrobustdeep2025,
  title = {A {{Video-Based Mobile Palmprint Dataset}} and an {{Illumination-Robust Deep Learning Architecture}} for {{Unconstrained Environments}}},
  author = {Ko{\c s}maz S{\"u}nnetci, Bet{\"u}l and Bing{\"o}l, {\"O}zkan and Gedikli, Ey{\"u}p and Ekinci, Murat and Do{\u g}an, Ramazan {\"O}zg{\"u}r and T{\"u}rk, Salih and G{\"u}ng{\"o}r, Nihan},
  year = 2025,
  month = oct,
  journal = {Applied Sciences},
  volume = {15},
  number = {21},
  pages = {11368},
  issn = {2076-3417},
  doi = {10.3390/app152111368}
}

@misc{contactlessbiometricsmarketworth398billion,
  title = {Contactless {{Biometrics Market}} Worth \$39.8 Billion by 2027 -- {{Report}} by {{MarketsandMarkets}}\texttrademark{}},
  howpublished = {\url{https://www.marketsandmarkets.com/PressReleases/touchless-contactless-biometrics.asp}}
}

@misc{tencentcloudlaunchespalmveinbiometrics2024,
  title = {Tencent {{Cloud}} Launches Palm Vein Biometrics for Contactless Payments \textbar{} {{Biometric Update}}},
  author = {Jadhav, Abhishek},
  year = 2024,
  month = sep,
  howpublished = {\url{https://www.biometricupdate.com/202409/tencent-cloud-launches-palm-vein-biometrics-for-contactless-payments}}
}

@misc{pressherevisabeginspilotsnew,
  title = {Press {{Here}}! {{Visa Begins Pilots}} of {{New Biometric Payment Card}}},
  howpublished = {\url{https://usa.visa.com/about-visa/newsroom/press-releases.releaseId.15401.html}}
}

@misc{tencentpartnersvisabringpalmpayment,
  title = {Tencent {{Partners}} with {{Visa}} to {{Bring Palm Payment}} to {{Singapore}}},
  howpublished = {\url{https://www.visa.com.sg/about-visa/newsroom/press-releases/tencent-partners-with-visa-to-bring-palm-payment-to-singapore.html}}
}

@misc{pococ65specs,
  title = {{{POCO C65 Specs}}},
  howpublished = {\url{https://www.mi.com/global/product/poco-c65/specs/}}
}

\end{document}